\documentclass[10pt,twocolumn,letterpaper]{article}

\usepackage{cvpr}              

\usepackage{titletoc}
\usepackage{graphicx}
\usepackage{url}
\usepackage{wrapfig}
\usepackage{graphicx} 
\usepackage{subcaption}

\usepackage{amsmath}
\usepackage{amsthm}
\usepackage{amssymb}
\usepackage{bbm}

\usepackage{minitoc}

\usepackage{bm} 
\usepackage{mathtools}
\usepackage{amsmath}
\usepackage{nicematrix}
\usepackage{physics}

\definecolor{cvprblue}{rgb}{0.21,0.49,0.74}
\usepackage[pagebackref,breaklinks,colorlinks=true,allcolors=cvprblue]{hyperref}
\usepackage{orcidlink}
\usepackage{amsmath} 
\usepackage{listings}
\usepackage{fancyvrb}

\usepackage{multirow}
\usepackage[table]{xcolor}

\usepackage{makecell}
\usepackage{fancyvrb}
\usepackage[most]{tcolorbox}
\usepackage{pifont}
\usepackage{arydshln} 
\usepackage{tabularx}
\usepackage{microtype}
\usepackage{tcolorbox}
\usepackage{xcolor}
\definecolor{codegray}{gray}{0.95}

\usepackage{booktabs} 
\usepackage{array}     
\usepackage{wrapfig}     
\usepackage{caption}   
\definecolor{MoonwaterBlue}{HTML}{6F9FB8}

\definecolor{baselinecolor}{gray}{.9}
\definecolor{ICLRLucky}{HTML}{2F6B8A}

\usepackage{booktabs,graphicx,amssymb}
\usepackage[table]{xcolor}
\providecolor{MoonwaterBlue}{HTML}{7289AB}

\usepackage[ruled,vlined]{algorithm2e}

\theoremstyle{definition}

\theoremstyle{plain}

\newcommand{\ThinkLocAuthor}[3]{%
  \href{mailto:#2}{\textcolor{black}{#1}}\textsuperscript{#3}%
}
\def\confName{CVPR}
\def\confYear{2027}

\title{ThinkLoc: Making Localization Thinkable through Grounding Actions}
\author{%
  {\fontsize{11}{13}\selectfont
   \ThinkLocAuthor{Xiangxuan Ren}{bunny_renxiangxuan@sjtu.edu.cn}{1}\enspace
   \ThinkLocAuthor{Pin Tang}{pin.tang@sjtu.edu.cn}{1}\enspace
   \ThinkLocAuthor{Guoqing Wang}{guoqing.wang@sjtu.edu.cn}{1}\enspace
   \ThinkLocAuthor{Liping Hou}{houliping1@huawei.com}{2}\enspace
   \ThinkLocAuthor{Haifeng Tu}{haifengtu@stu.hit.edu.cn}{3}\enspace
   \ThinkLocAuthor{Guodongfang Zhao}{zhaoguodongfang@huawei.com}{2}\enspace
   \ThinkLocAuthor{Chao Ma}{chaoma@sjtu.edu.cn}{1}%
   \textsuperscript{*}}\\[0.12em]
  {\fontsize{11}{13}\selectfont
   \textsuperscript{1}MoE Key Lab of Artificial Intelligence, AI Institute,
   Shanghai Jiao Tong University}\\[-0.25em]
  {\fontsize{11}{13}\selectfont
   \textsuperscript{2}Huawei Technologies Ltd. \qquad
   \textsuperscript{3}Harbin Institute of Technology}\\[-0.12em]
  {\footnotesize\ttfamily
   \{bunny\_renxiangxuan, pin.tang, guoqing.wang, chaoma\}@sjtu.edu.cn}\\[-0.22em]
  {\footnotesize\ttfamily
   \{houliping1, zhaoguodongfang\}@huawei.com\quad haifengtu@stu.hit.edu.cn}\\[-0.05em]
  {\small Project page: \url{https://thinkloc.github.io}}%
}

\begin{document}

\twocolumn[{
\renewcommand\twocolumn[1][]{#1}
\maketitle
\begin{center}
    \vspace{-8mm}
    \includegraphics[width=0.88\textwidth]{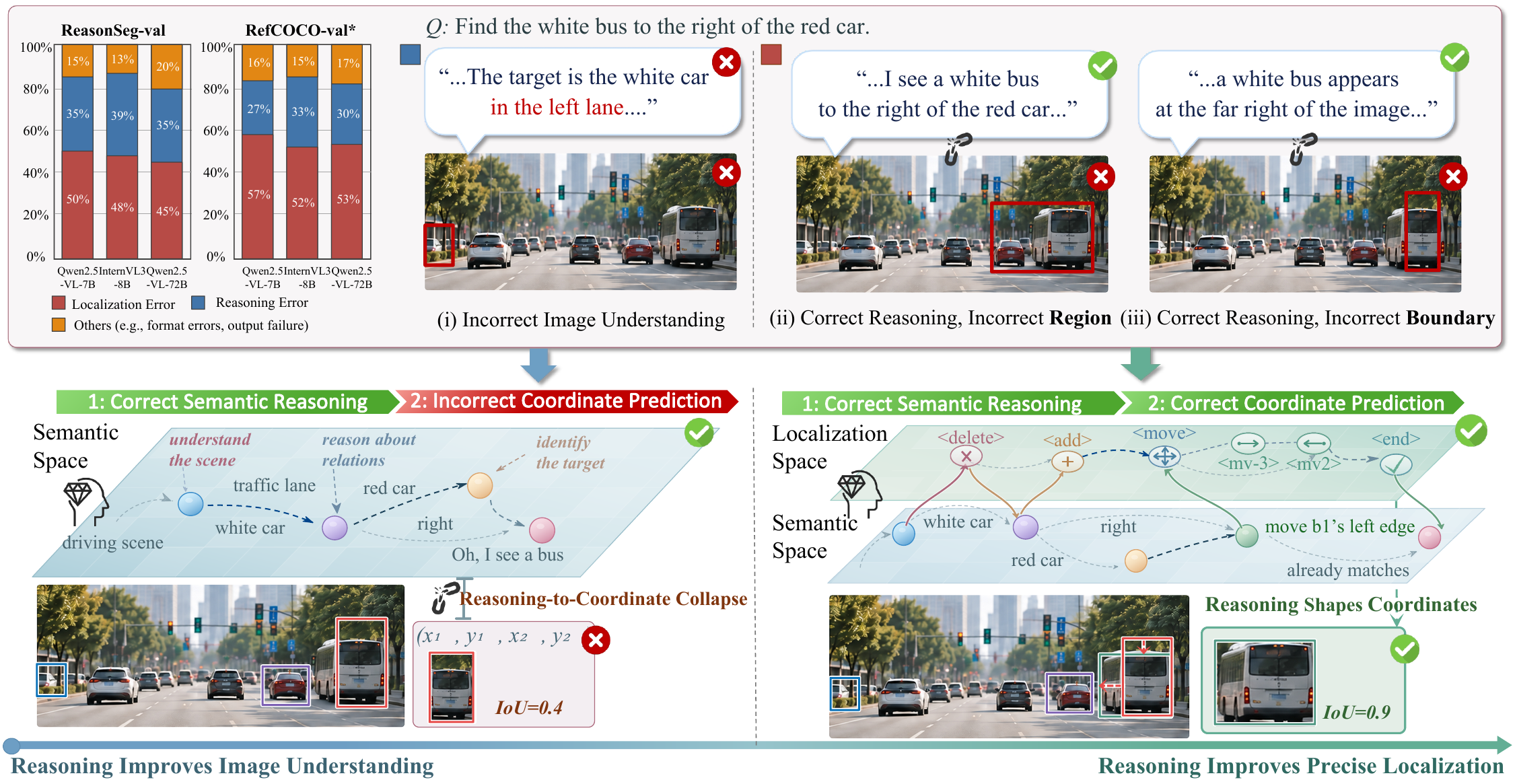}
    \captionof{figure}{\textbf{Top}: Grounding error analysis reveals \textit{Reasoning-to-Coordinate Collapse}: even with correct semantic reasoning, models often localize the incorrect region or produce inaccurate boundaries.
    \textbf{Bottom}: \textit{ThinkLoc} brings localization into the reasoning process, enabling semantic understanding and coordinate formation to evolve together and allowing reasoning to shape precise localization.}
    \label{fig:intro}
\end{center}
}]

\begin{abstract}
Reasoning has become fundamental to modern Vision-Language Models (VLMs), extending visual understanding beyond direct prediction.
In visual grounding, however, reasoning remains largely semantic, leaving precise localization outside the reasoning process.
We term this gap \textit{Reasoning-to-Coordinate Collapse}: 
VLMs can identify the correct target yet still predict inaccurate coordinates because localization is not explicitly modeled during reasoning.
We present \textbf{ThinkLoc}, a paradigm that makes localization itself an explicit part of reasoning.
ThinkLoc represents localization updates as executable grounding primitives and carries the evolving localization throughout the reasoning trajectory, enabling VLMs to reason over and act on coordinates alongside semantic interpretation.
To optimize this reasoning process, we examine the visual evidence that guides localization. We find that the emphasis shifts from object interiors during initial localization to boundary evidence during subsequent coordinate updates. This observation motivates E²RPO, which combines geometric progress with counterfactual evidence attribution to assign credit to grounding actions.
Extensive experiments across visual grounding tasks show the effectiveness of ThinkLoc, with particularly notable improvements in precise localization under strict localization criteria.
These results highlight the potential of localization-space reasoning for broader systems where precise spatial grounding is critical.
\end{abstract}  
\vspace{-1em}
\vspace{-1em}
\section{Introduction}
\label{sec:intro}

Reasoning has become a defining capability of modern large models, enabling them to solve complex problems through iterative inference~\cite{wei2022chain,yao2023treeofthoughts, deepseekmath,deepseekr1,tang2026pixelpilot}.
In vision-language models (VLMs), such reasoning extends visual understanding beyond direct prediction by progressively gathering and integrating visual evidence~\cite{qi2025cogcom,lai2026mini,wang2026learning,hong2025deepeyesv2,dong2025insightv,man2025argus,wu2026gcot,bigverdi2025perception}.
Visual grounding provides a natural setting for studying this capability, as it requires models to identify a referred target and precisely localize it in an image~\cite{wang2025vgr,chen2023shikra,you2023ferret,kang2025localizationheads,li2026groundingme,hu2025groundingsuite}.
Existing reasoning-based grounding methods primarily focus on understanding the target through scene context, object attributes, and spatial relations~\cite{bai2025univg,liu2025visualrft,liu2025segzero,cai2025naver,kang2026vgent,sun2025intentiongrounding}.
However, identifying the correct target does not necessarily yield accurate coordinates.
While semantic understanding benefits from explicit reasoning, precise localization remains largely an implicit prediction.
\textit{How can reasoning directly contribute to coordinate formation?}

\begin{figure*}[t]
  \centering
   \includegraphics[width=\linewidth]{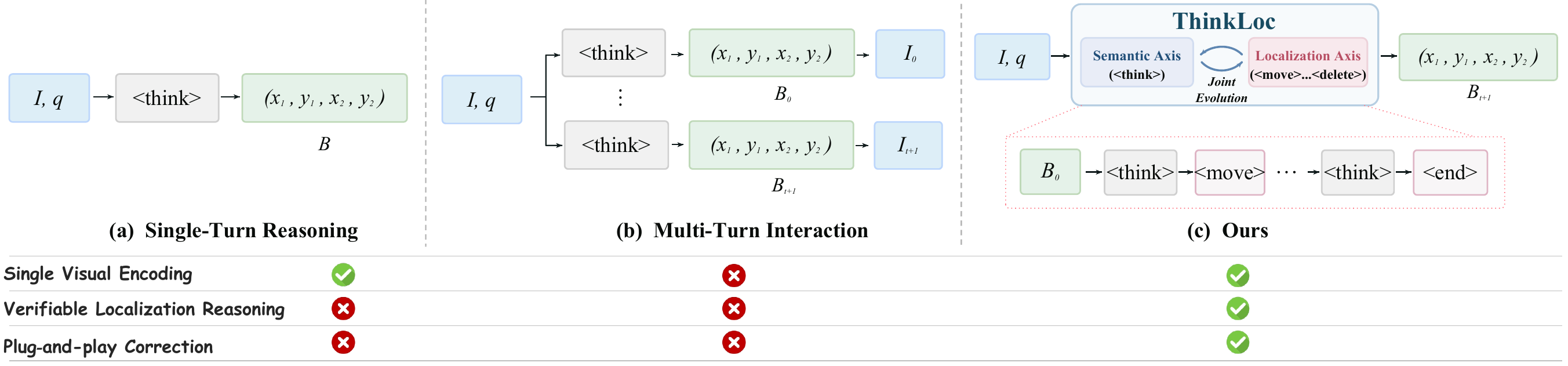}
    \caption{
(a) Single-turn methods predict coordinates after semantic reasoning.
(b) Multi-turn methods refine localization via visual feedback but keep coordinates implicit.
(c) ThinkLoc models coordinate changes as explicit reasoning primitives within a unified trajectory.}
   \label{fig:relatedwork}
\vspace{-1em}
\end{figure*}

To investigate this question, we examine how reasoning relates to localization accuracy.
Our error analysis in Fig.~\ref{fig:intro} reveals a recurring failure mode: models \emph{correctly} identify the referred target and reason about its visual properties, yet still produce \emph{inaccurate} coordinates.
We term this mismatch \textit{Reasoning-to-Coordinate Collapse}, where successful semantic reasoning fails to translate into precise localization.
Recent methods attempt to address localization errors through iterative visual interaction, gathering additional observations to refine predictions~\cite{cao2025groundr1,sun2026regionreasoner,li2026deepscan,zhang2026seeitsayitsorted}.
However, as illustrated in Fig.~\ref{fig:relatedwork}, these methods largely rely on renewed visual interpretation, with coordinates predicted at the end of each reasoning round.
Consequently, reasoning remains focused on interpreting refreshed visual observations, while coordinate formation remains largely implicit: VLMs are effectively \textit{thinking} in semantics while still \textit{guessing} in pixels.

In this work, we rethink chain-of-thought reasoning for visual grounding by making localization itself an explicit part of the reasoning trace.
Our key insight is that \emph{VLMs should leverage their reasoning capabilities not only to identify the target, but also to reason about how its coordinates are formed, rather than treating them as mere numerical outputs of semantic understanding}.
We introduce \textbf{ThinkLoc}, a paradigm in which semantic reasoning and coordinate formation evolve jointly within a unified reasoning trajectory. This perspective raises three key challenges:

\textit{First}, how can coordinate formation be explicitly represented in reasoning?
Our analysis shows that relative updates provide a more effective formulation by explicitly specifying the direction and magnitude of each correction.
This motivates us to formulate localization updates as thought primitives, instantiated through executable grounding actions, including \texttt{<move>}, \texttt{<add>}, and \texttt{<delete>}.
These primitives allow the model to reason about and directly modify its coordinates, turning localization refinement into an explicit part of reasoning.

\textit{Second}, how can coordinate formation evolve alongside semantic reasoning?
One possible approach is to alternate between semantic reasoning and coordinate updates through multi-turn visual interaction.
However, repeatedly revisiting the image incurs substantial computational overhead.
More importantly, our analysis reveals that longer interaction chains can compound localization errors across rounds.
ThinkLoc instead integrates semantic reasoning and grounding actions into a single autoregressive trajectory under a shared visual context.
This allows each coordinate update to build on the preceding localization state without repeated visual encoding, enabling more efficient and accurate refinement.

\textit{Third}, how can the model learn to make effective coordinate corrections?
Making localization updates explicit does not guarantee improved localization accuracy.
Beyond geometric progress, our analysis reveals a shift in sensitivity to visual evidence, from object interiors when proposing a box to object boundaries when adjusting its coordinates.
This motivates \textit{E$^2$RPO}, which extends GRPO~\cite{deepseekmath} by combining route-level geometric utility with counterfactual edge-evidence attribution.
These signals encourage accurate coordinate refinement grounded in relevant visual evidence.

Extensive experiments across diverse visual grounding benchmarks demonstrate the effectiveness of ThinkLoc, with particularly pronounced gains under strict localization criteria.
We further show that the benefits of localization-aware reasoning extend to multi-turn visual understanding and localization-sensitive tasks in robotics and autonomous driving, where precise grounding is critical for reliable interaction and control.

\noindent Our contributions are summarized as follows:
\begin{itemize}
    \item We identify \textit{Reasoning-to-Coordinate Collapse}, revealing a persistent gap between semantic reasoning and precise coordinate prediction, and motivating localization as an explicit part of reasoning.

    \item We introduce \emph{ThinkLoc}, a paradigm that formulates grounding actions as thought primitives, enabling semantic and coordinate reasoning within a single autoregressive trajectory without repeated visual interaction.

    \item We reveal a shift in visual evidence from object interiors toward boundaries during localization reasoning and develop \textit{E$^2$RPO} to optimize geometric progress and action-relevant visual evidence through counterfactual verification.
\end{itemize}

\section{Related Work}
\label{sec:related_work}

\noindent\textbf{Reasoning-enhanced visual grounding.}
Inspired by Chain-of-Thought reasoning~\cite{wei2022chain}, recent methods incorporate reasoning to improve visual grounding~\cite{xu2025llavacot,TL:MM-CoT,zhang2024llava,man2025argus,cai2025naver,chen2025codegrounding,mehrab2026partgrounding}.
R1-style approaches further enhance grounding through verifiable rewards~\cite{liu2026visionreasoner,liu2025visualrft,liu2025segzero,shen2025vlmr1,jiang2025rex,bai2025univg,pixelreasoner2025wang,huang2026rsground}.
Grounded CoT methods interleave reasoning with visual evidence or coordinates~\cite{wu2026gcot,zhang2026thinkinggrounding,zhang2026ivgr}, while VGent~\cite{kang2026vgent} separates semantic reasoning from box selection.
Other studies investigate grounding through visual attention~\cite{kang2025localizationheads,wu2025flmm} or expose limitations in fine-grained localization~\cite{li2026groundingme,hu2025groundingsuite}.
Despite these advances, coordinates are typically treated as direct predictions or grounding evidence, rather than explicit changes to the current localization.
ThinkLoc instead formulates coordinate corrections as executable thought primitives, allowing semantic reasoning and localization to evolve jointly.


\vspace{2pt}
\noindent\textbf{Iterative localization.}
Prior work improves grounding through successive localization
updates~\cite{sun2021iterativeshrinking,liao2025selfcorrect}.
GETok~\cite{getok} refines grid-based proposals with relative offsets.
Ground-R1~\cite{cao2025groundr1} and IVT~\cite{ivt} obtain new visual
observations through cropping and rendering, respectively. Related
iterative strategies appear in reasoning segmentation and part-level
grounding~\cite{du2026samveteran,zhu2025segagent,he2025rsagent,sun2026regionreasoner,mehrab2026partgrounding}
and in visual reasoning~\cite{zhang2026seeitsayitsorted,li2026deepscan,ma2026seeing,jeong2026draftvisual}.
CoEvolve~\cite{sun2026coevolve} refines coordinate fields with a separate
bidirectional editor. ThinkLoc instead integrates successive coordinate corrections with semantic reasoning within a single autoregressive trajectory, avoiding repeated visual encoding (Fig.~\ref{fig:relatedwork}).

\vspace{2pt}
\noindent\textbf{Policy optimization for grounded reasoning.}
Recent methods improve credit assignment beyond response-level rewards through process supervision and token-level optimization~\cite{yu2026dapo,guo2026segmentspo,cui2025processprime,wu2026tokenrewards,min2026perceval}.
For multimodal reasoning, PAPO~\cite{wang2026perceptionpapo} encourages visual dependence, while SRPO~\cite{jiang2026structured} introduces structured credit assignment.
Ground-R1~\cite{cao2025groundr1}, ViGoRL~\cite{sarch2026groundedvigorl}, and VisionCoach~\cite{lee2026visioncoach} further incorporate visual grounding into reinforcement learning.
However, these approaches do not explicitly optimize the boundary evidence required for precise coordinate corrections.
E$^2$RPO instead combines route-level geometric credit with counterfactual attribution to target-boundary evidence.

\begin{figure*}[t]
  \centering
   \includegraphics[width=0.88\linewidth]{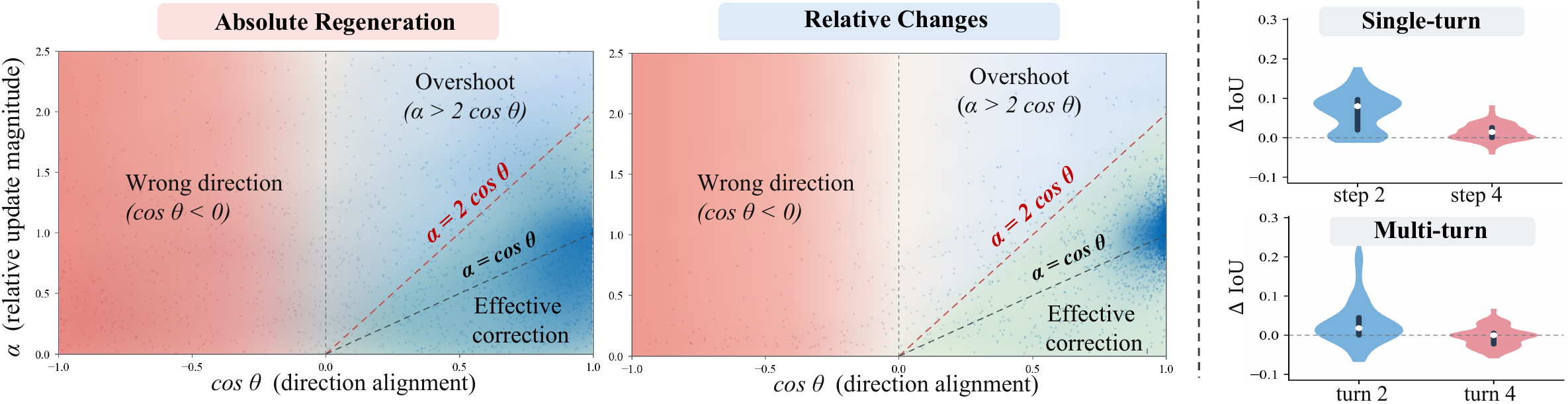}
   
\caption{
\textbf{Geometric analysis of progressive localization.}
\textbf{Left}: Each blue point represents a predicted coordinate correction, characterized by directional alignment ($\cos\theta$) and relative magnitude ($\alpha$). Shaded regions distinguish wrong-direction, overshooting, and effective corrections. Relative updates yield more corrections in the effective region than absolute regeneration.
\textbf{Right}: Distributions of localization improvement ($\Delta\mathrm{IoU}$) under single-turn reasoning and multi-turn visual interaction. Violin width indicates sample density.
}

   \label{fig:rethink}
\end{figure*}

\section{Methods}

\subsection{Preliminary Analysis}
\label{sec:rethinking}
In this work, we seek to understand how reasoning can improve localization toward precise coordinates.
Human localization provides a useful intuition: precise boundaries are often established through successive corrections to a current spatial hypothesis.
We therefore first train a \textit{multi-turn grounding framework} that realizes this progressive localization process, revealing two key observations:

\noindent\textbf{First}, effective coordinate corrections depend on both direction and magnitude.
At step $t$, a correction can be represented either by regenerating the next box $B_{t+1}$ or by predicting a relative update $\delta_t=B_{t+1}-B_t$.
To analyze the geometry of these corrections, let $e_t=B^\ast-B_t$ denote the residual to the ground-truth box $B^\ast$.
After normalizing both vectors by the current box dimensions, we characterize each correction by its directional alignment
$\cos\theta_t=\frac{\langle e_t,\delta_t\rangle}{\|e_t\|_2\|\delta_t\|_2}$
and relative magnitude
$\alpha_t=\frac{\|\delta_t\|_2}{\|e_t\|_2}$.
The normalized reduction in squared coordinate error is
\begin{equation}
    \begin{aligned}
    G_t
    &=\frac{\|e_t\|_2^2-\|e_t-\delta_t\|_2^2}
            {\|e_t\|_2^2}\\
    &=\cos^2\theta_t-(\alpha_t-\cos\theta_t)^2.
    \end{aligned}
    \label{eq:correction_gain}
\end{equation}
Thus, a positive geometric gain requires both a correct direction ($\cos\theta_t>0$) and an appropriate magnitude ($0<\alpha_t<2\cos\theta_t$).
Fig.~\ref{fig:rethink} (left) visualizes predicted corrections in this direction-magnitude space, where each blue point represents one coordinate update.
Compared with absolute regeneration, relative prediction concentrates more corrections in the effective region, indicating that explicitly modeling coordinate changes leads to more reliable spatial updates.

\vspace{2pt}
\noindent\textbf{Second}, localization can improve without repeatedly refreshing visual observations.
Multi-turn grounding typically couples two processes: updating the visual observation and correcting the current localization,
\begin{equation}
    I_{t+1}=\mathcal{R}(I_t,B_t),
    \qquad
    B_{t+1}=\mathcal{U}(I_{t+1},q,B_t),
\end{equation}
where $\mathcal{R}$ refreshes the visual observation and $\mathcal{U}$ updates the localization.
To isolate their effects, we compare multi-turn interaction with successive corrections under a fixed visual context.
As shown in Fig.~\ref{fig:rethink} (right), substantial localization gains are retained without observation refresh, whereas additional interaction rounds yield diminishing gains and can introduce erroneous corrections.
These findings suggest that localization can evolve over shared visual evidence without repeatedly encoding the image.
Together, they motivate ThinkLoc to compose explicit relative localization updates within a single autoregressive reasoning trajectory.

\subsection{Problem Formulation}
\label{sec:problem_formulation}
\begin{figure}[t]
  \centering
  \includegraphics[width=0.85\linewidth]{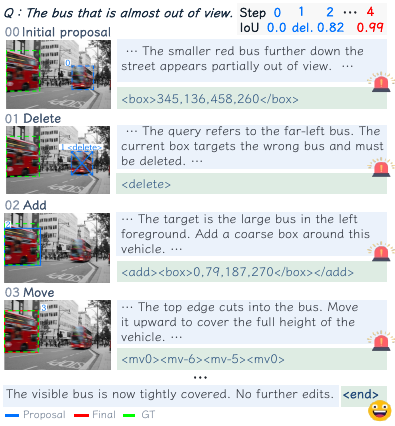}
\caption{
\textbf{Example of ThinkLoc reasoning.}
When the initial prediction targets the wrong bus, semantic reasoning identifies the correct target, guiding \texttt{<delete>} and \texttt{<add>} to recover its location and \texttt{<move>} to achieve precise boundary alignment.
ThinkLoc enables target reassessment and precise coordinate correction within a unified reasoning trajectory.
}
  \label{fig:format}
  \vspace{-2em}
\end{figure}

ThinkLoc augments semantic reasoning with an explicit localization axis, along which the current localization evolves throughout the reasoning trajectory.
At step $t$, the preceding reasoning $\tau_{<t}$ and current localization $B_t$ jointly determine a localization action
\begin{equation}
\begin{gathered}
    a_t \sim
    \pi_\theta(\cdot \mid I,q,B_t,\tau_{<t}),
    \\
    B_{t+1}=\mathcal{E}(B_t,a_t),
    \quad
    a_t\in\mathcal{A}_{\mathrm{loc}},
\end{gathered}
\label{eq:localization_policy}
\end{equation}
where $a_t$ explicitly describes how the localization should evolve and $\mathcal{E}$ executes this transition in coordinate space.
In this way, semantic interpretation and coordinate formation evolve within the same reasoning process as shown in Fig.~\ref{fig:format}.

\vspace{2pt}
\noindent\textbf{Localization reasoning primitives.}
We instantiate the localization axis with four types of grounding actions:
$\mathcal{A}_{\mathrm{loc}}
=
\mathcal{A}_{\mathrm{move}}
\cup
\mathcal{A}_{\mathrm{add}}
\cup
\mathcal{A}_{\mathrm{delete}}
\cup
\mathcal{A}_{\mathrm{end}}$.
Specifically, \texttt{<move>} adjusts box boundaries, \texttt{<add>} creates a new localization using the backbone's native box representation, \texttt{<delete>} removes an existing localization, and \texttt{<end>} terminates the current route.
For \texttt{<move>}, we define a discrete movement vocabulary
$\mathcal{V}_{\mathrm{mv}}
=
\{\texttt{<mv-}K\texttt{>},\ldots,\texttt{<mv0>},\ldots,\texttt{<mv}K\texttt{>}\}$,
with geometrically spaced displacement levels
$\Psi=\{0,\pm\epsilon,\pm2\epsilon,\ldots,\pm2^{K-1}\epsilon\}$,
where $\epsilon=0.003$.
Each \texttt{<move>} selects a displacement for each box boundary, scaled by the corresponding box width or height.
This geometric spacing preserves fine-grained precision for small corrections while covering large displacements with a compact vocabulary, enabling efficient localization updates.

\vspace{2pt}
\noindent\textbf{Data curation.}
\label{sec:data_curation}
Existing grounding CoT data provide little guidance on \emph{how} an imperfect localization should evolve.
To bridge this gap, we develop an automated pipeline that converts standard grounding annotations into localization-space reasoning trajectories.
For each sample, we first obtain initial localizations from a frozen grounding model, providing realistic starting points that reflect inference-time errors.
Each prediction is matched to the ground-truth instance with the highest IoU.
Predictions with very low overlap are replaced through a \texttt{<delete>}-\texttt{<add>} route.
For others, each box boundary is moved toward its target boundary using the largest available displacement $\texttt{<mv}^{\ast}\texttt{>}$.
Finally, a multimodal teacher annotates concise \texttt{<think>} spans conditioned on the current localization and the prescribed next action.

\begin{figure*}[t]
  \centering
   \includegraphics[width=0.9\linewidth]{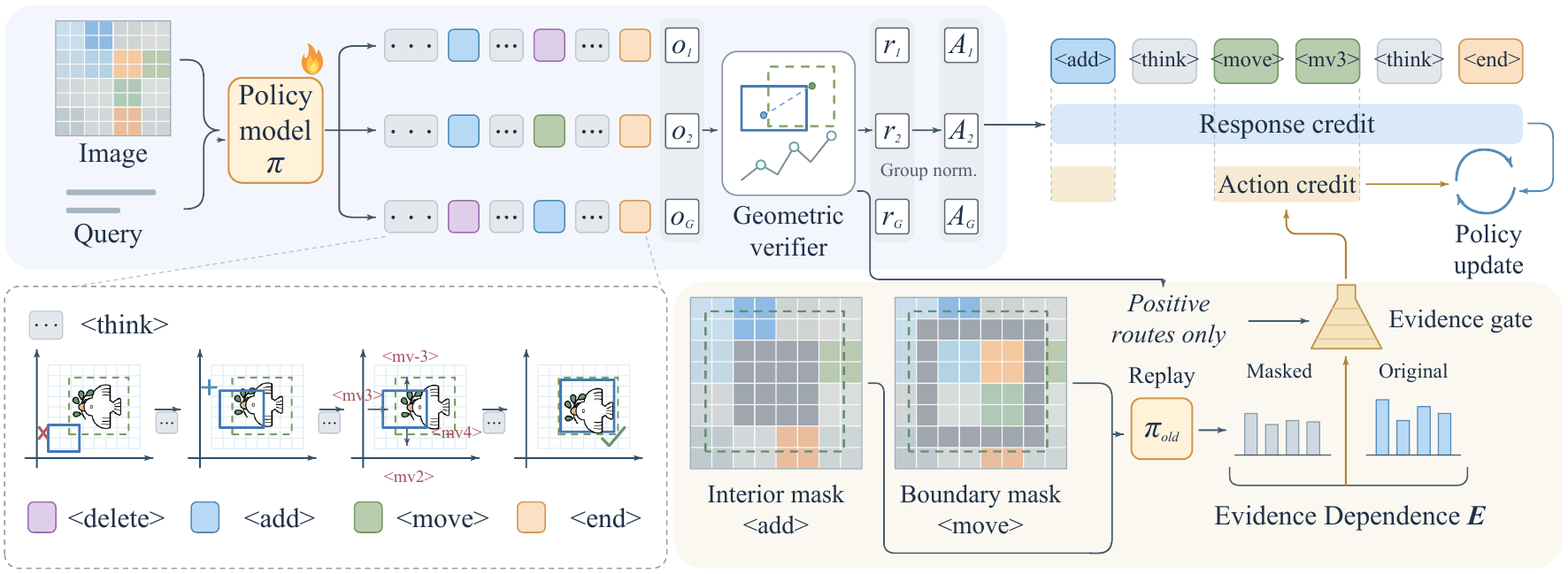}
\caption{\textbf{ThinkLoc optimization with E$^2$RPO.}
Two-level credit assignment guides the optimization: response-level credit evaluates the overall trajectory, while action-level credit couples geometric progress with evidence-aware signals via counterfactual attribution.}
   \label{fig:overview}
\vspace{-1em}
\end{figure*}

\subsection{Policy Optimization: E\texorpdfstring{$^2$}{2}RPO}
\label{sec:policy_optimization}

Supervised fine-tuning teaches the model to imitate predefined correction trajectories, but does not explicitly account for the geometric outcomes of its generated actions.
We therefore introduce \textit{E$^2$RPO}, extending GRPO~\cite{deepseekmath} with route-level geometric credit and counterfactual edge-evidence attribution to optimize localization reasoning.

\subsubsection{Reward Design}

\vspace{2pt}
\noindent\textbf{Localization reward.}
We evaluate both the initial and final localization to encourage accurate predictions throughout the reasoning trajectory.
For each input $x_i=(I_i,q_i)$ with ground-truth boxes $\mathcal{B}_i^*$, the policy samples $K$ reasoning trajectories, indexed by $j$.
Executing their grounding actions yields initial and final predictions $\widehat{\mathcal{B}}^0_{i,j}$ and $\widehat{\mathcal{B}}^T_{i,j}$.
We measure localization quality across multiple IoU thresholds:
\begin{equation}
\begin{aligned}
Q(\mathcal{B},\mathcal{B}^{*})
&=
\frac{1}{|\mathcal{H}|}
\sum_{\eta\in\mathcal{H}}
\frac{N_{\eta}(\mathcal{B},\mathcal{B}^{*})}
{\max(|\mathcal{B}|,|\mathcal{B}^{*}|)},\\
N_{\eta}(\mathcal{B},\mathcal{B}^{*})
&=
\sum_{(m,n)\in M}
\mathbb{I}\big[
\operatorname{IoU}(B_m,B_n^{*})\geq\eta
\big].
\end{aligned}
\label{eq:multi_precision_quality}
\end{equation}
Here, $\mathcal{H}=\{0.5,0.75,0.9\}$ and $M$ denotes maximum-IoU matching between predictions and ground truth.
The initial and final localization rewards are
$R^0_{i,j}=Q(\widehat{\mathcal{B}}^0_{i,j},\mathcal{B}_i^*)$
and
$R^T_{i,j}=Q(\widehat{\mathcal{B}}^T_{i,j},\mathcal{B}_i^*)$,
respectively.

\vspace{4pt}
\noindent\textbf{Process reward.}
Final localization quality alone does not distinguish effective corrections from unnecessary or erroneous updates.
We therefore evaluate the geometric utility $U_{i,j,r}$ of each localization route $r$.
For \texttt{<add>} and \texttt{<delete>}, utility measures whether the action correctly adds or removes a target.
For \texttt{<move>}, it combines boundary-wise directional correctness with realized localization progress:
\begin{equation}
\begin{aligned}
U^{\mathrm{move}}_{i,j,r}
&=
\lambda_{\mathrm{dir}}D_{i,j,r}
+\lambda_{\mathrm{prog}}\Phi_{i,j,r},\\
\Phi_{i,j,r}
&\in\{0,0.25,0.5,1\}.
\end{aligned}
\end{equation}
Here, $D_{i,j,r}$ evaluates whether the predicted boundary movements follow the correct directions, while $\Phi_{i,j,r}$ quantizes their achieved geometric progress.
The process reward $R^{\mathrm{proc}}_{i,j}$ averages route utilities, assigning zero to unresolved routes.

\vspace{4pt}
\noindent\textbf{Overall reward.}
We combine initial localization quality, geometric progress, and final accuracy to evaluate the complete trajectory:
\begin{equation}
R_{i,j}
=
F_{i,j}
\left(
1+\lambda_0 R^0_{i,j}
+\lambda_{\mathrm{final}}R^T_{i,j}
+\lambda_{\mathrm{proc}}R^{\mathrm{proc}}_{i,j}
\right),
\label{eq:executable_total_reward}
\end{equation}
where $F_{i,j}\in\{0,1\}$ indicates format validity.

\subsubsection{Route-Level Credit Assignment}
\label{sec:route_advantage}

While the overall reward captures localization quality and geometric progress, standard GRPO assigns the same group-relative advantage to all tokens in a response, overlooking differences among localization routes.
To provide more precise credit assignment, we compute route-level advantages from their geometric utilities.
For each prompt $i$, we pool the utilities of all active routes across $K$ rollouts:

\begin{equation}
A^{\mathrm{route}}_{i,j,r}
=
\frac{
U_{i,j,r}-\mu(\mathcal{P}_i)
}{
\sigma(\mathcal{P}_i)+\epsilon
}.
\label{eq:route_relative_advantage}
\end{equation}
We assign $A^{\mathrm{route}}_{i,j,r}$ only to the corresponding localization-action tokens, while semantic reasoning tokens retain the response-level GRPO advantage.
This distinguishes the contributions of individual spatial decisions while preserving supervision for the overall reasoning trajectory.

\begin{table*}[t]
\centering
\setlength{\tabcolsep}{16pt}
\renewcommand{\arraystretch}{0.96}
\providecolor{MoonwaterBlue}{HTML}{7289AB}
\providecommand{\recTBD}{\textcolor{black!40}{--}}
\caption{\textbf{Referring expression comprehension at standard and stricter IoU thresholds.} (a) $\mathrm{Acc}@0.5$ (\%) on standard splits, with Avg.\ over eight splits. (b) Split-averaged accuracy at stricter IoU thresholds. $\dagger$ indicates results reproduced under the same evaluation protocol. We score the boxes returned by the generated trajectory, using the state after the last valid action if decoding is truncated.}
\label{tab:rec}
\resizebox{\textwidth}{!}{
\begin{tabular}{l*{9}{c}}
\toprule
\multicolumn{1}{l}{\multirow{2}{*}{\textbf{Method (Acc@0.5)}}} & \multicolumn{3}{c}{\cellcolor{orange!12}\textbf{RefCOCO}} & \multicolumn{3}{c}{\cellcolor{yellow!18}\textbf{RefCOCO+}} & \multicolumn{2}{c}{\cellcolor{blue!9}\textbf{RefCOCOg}} & \multirow{2}{*}{\textbf{Avg.}} \\
\cmidrule(lr){2-4}\cmidrule(lr){5-7}\cmidrule(lr){8-9}
& \textbf{Val} & \textbf{TestA} & \textbf{TestB} & \textbf{Val} & \textbf{TestA} & \textbf{TestB} & \textbf{Val} & \textbf{Test} & \\
\midrule
Grounding DINO-L~\cite{liu2023grounding} & 90.6 & 93.2 & 88.2 & 82.8 & 89.0 & 75.9 & 86.1 & 87.0 & 86.6 \\
Ground-R1~\cite{cao2025groundr1} & 92.9 & 93.9 & 88.0 & 86.5 & 90.8 & 78.8 & 90.1 & 90.2 & 88.9 \\
GETok-R1~\cite{getok}
& 90.9 & 93.6 & --
& 87.1 & 90.8 & --
& 89.9 & 89.2 & -- \\
DiG-8B~\cite{tao2026dig} & 90.0 & 91.9 & 86.4 & 84.2 & 87.7 & 77.6 & 87.7 & 88.0 & 86.7 \\
VisionReasoner$^\dagger$~\cite{liu2026visionreasoner} & 89.1 & 91.0 & 87.0 & 85.0 & 87.6 & 78.8 & 87.6 & 88.5 &86.8  \\
\noalign{\vskip 0.8pt}\hdashline[1.2pt/1pt]\noalign{\vskip 0.8pt}
\textit{Qwen2.5-VL-7B}~\cite{bai2025qwen2} & 90.0 & 92.5 & 85.4 & 84.2 & 89.1 & 76.9 & 87.2 & 87.2 & 86.6 \\
\rowcolor{MoonwaterBlue!14} \textbf{ThinkLoc-7B} & 92.4 & 94.5 & 87.8 & 88.0 & 92.3 & 81.6 & 88.9 & 88.2 & 89.2 \\
\noalign{\vskip 0.8pt}\hdashline[1.2pt/1pt]\noalign{\vskip 0.8pt}
\textit{Qwen3-VL-8B}~\cite{bai2025qwen3} & 92.0 & 93.6 & 87.9 & 86.6 & 91.2 & 80.7 & 88.8 & 88.8 & 88.7 \\
\rowcolor{MoonwaterBlue!14} \textbf{ThinkLoc-8B} & \textbf{94.8} & \textbf{95.1} & \textbf{90.6} & \textbf{89.5} & \textbf{92.4} & \textbf{83.6} & \textbf{90.0} & \textbf{90.3} & \textbf{90.8} \\
\specialrule{0.75pt}{3pt}{3pt}
\multicolumn{1}{l}{\textbf{Split-Avg. Acc@IoU}} & \cellcolor{orange!8}@0.5 & \cellcolor{orange!8}@0.7 & \cellcolor{orange!8}@0.9 & \cellcolor{yellow!12}@0.5 & \cellcolor{yellow!12}@0.7 & \cellcolor{yellow!12}@0.9 & \cellcolor{blue!7}@0.5 & \cellcolor{blue!7}@0.7 & \cellcolor{blue!7}@0.9 \\
\specialrule{0.2pt}{2pt}{2pt}
\textit{Qwen2.5-VL-7B}~\cite{bai2025qwen2} & 89.3 & 80.0 & 53.5 & 83.4 & 73.7 & 49.6 & 87.2 & 76.2 & 52.0 \\
\rowcolor{MoonwaterBlue!14}\textbf{ThinkLoc-7B} & 91.6 & 82.8 & 60.1 & 87.3 & 77.1 & 56.4 & 88.6 & 80.8 & 58.2 \\
\rowcolor{MoonwaterBlue!14}$\Delta$ \textbf{(vs. Qwen2.5-VL-7B)} & \textbf{+2.3} & \textbf{+2.8} & \textbf{+6.6} & \textbf{+3.9} & \textbf{+3.4} & \textbf{+6.8} & \textbf{+1.4} & \textbf{+4.6} & \textbf{+6.2} \\
\bottomrule
\end{tabular}
}

\end{table*}

\subsubsection{Counterfactual Edge-Evidence Attribution}
\label{sec:counterfactual_edge_evidence}

Route-level advantage evaluates the geometric utility of localization actions but does not account for their supporting visual evidence.
While existing perception-aware optimization methods encourage general visual dependence, our analysis reveals a grounding-specific characteristic: accurate coordinate corrections exhibit stronger dependence on object-boundary evidence, whereas initial localization relies more on object-interior cues.
This motivates us to explicitly incorporate boundary-relevant evidence into policy optimization through counterfactual attribution.

To measure this dependence, we compare the likelihood of generated actions under the original image $I_i$ and a counterfactual image $\widetilde I_{i,j}$, while keeping the reasoning trajectory fixed.
Specifically, we mask target interiors for credited \texttt{<add>} actions and narrow target-boundary bands for other eligible corrections, reflecting their distinct evidence requirements.
For efficiency, the selected regions within each rollout are merged into a single counterfactual image.
Let $\mathcal{T}_{i,j,r}$ denote the action-token positions of route $r$.
We measure its evidence dependence by the change in action log-likelihood:
\begin{equation}
\begin{aligned}
E_{i,j,r}
&=
\frac{1}{|\mathcal{T}_{i,j,r}|}
\sum_{t\in\mathcal{T}_{i,j,r}}
\Big[
\log \pi_{\mathrm{old}}(y_t\mid I_i,q_i,y_{<t})
\\
&\quad-
\log \pi_{\mathrm{old}}(y_t\mid \widetilde I_{i,j},q_i,y_{<t})
\Big].
\end{aligned}
\label{eq:edge_evidence_score}
\end{equation}
A larger $E_{i,j,r}$ indicates stronger dependence on the selected visual evidence, as removing it causes a greater reduction in action likelihood.

However, evidence dependence alone does not guarantee an effective localization update.
We therefore assign additional credit only to routes with positive geometric utility and relative advantage:
\begin{equation}
A^{\mathrm{E^2}}_{i,j,r}
=
\left[A^{\mathrm{route}}_{i,j,r}\right]_+
\mathbbm{1}[U_{i,j,r}>0]
\left(g(E_{i,j,r})-1\right),
\label{eq:e2_advantage}
\end{equation}
where $g(E)\geq1$ is a bounded nondecreasing function.
The resulting evidence bonus is applied only to the corresponding localization-action tokens.

\begin{table}[t]
\centering
\scriptsize
\setlength{\tabcolsep}{6pt}
\renewcommand{\arraystretch}{1.06}
\caption{%
  \textbf{Segmentation results.}
  We report gIoU (\%) on ReasonSeg and cIoU (\%) on the RefCOCO-family splits.
  $\dagger$ indicates results reproduced under the same evaluation
  protocol as ThinkLoc.
}
\label{tab:res}
\resizebox{\linewidth}{!}{%
\begin{tabular}{lccccc}
\toprule
\multirow{2}{*}{\textbf{Method}}
& \multicolumn{2}{c}{\cellcolor{orange!12}\textbf{ReasonSeg}}
& \cellcolor{blue!9}\textbf{RefC}
& \cellcolor{blue!9}\textbf{RefC+}
& \cellcolor{blue!9}\textbf{RefCg} \\
\cmidrule(lr){2-3}\cmidrule(lr){4-6}
& \textbf{Val.}
& \textbf{Test}
& \textbf{TestA}
& \textbf{TestA}
& \textbf{Test} \\
\midrule

Seg-R1~\cite{you2025segr1}
& 58.6 & 56.7 & 78.7 & 70.9 & 71.4 \\

SAM-R1~\cite{huang2026samr1}
& 64.0 & 60.2 & 79.2 & 74.7 & 73.1 \\

VisionReasoner$^{\dagger}$~\cite{liu2026visionreasoner}
& \textbf{66.3} & 63.6 & 79.3 & 72.2 & 72.2 \\

\rowcolor{MoonwaterBlue!14}
\textbf{ThinkLoc}
& 65.8 & \textbf{64.6}
& \textbf{80.3} & \textbf{77.2} & \textbf{74.6} \\

\bottomrule
\end{tabular}%
}
\vspace{-1em}
\end{table}

\section{Experiments}
\label{sec:experiments}

\subsection{Experimental Setup}
\label{sec:experimental_setup} 

\begin{table}[t]
\centering
\scriptsize
\setlength{\tabcolsep}{3.8pt}
\renewcommand{\arraystretch}{1.06}
\caption{
\textbf{Performance on RealVLG.}
RealVLG targets robotic manipulation requiring precise localization.
}
\label{tab:realvlg_results}
\resizebox{\linewidth}{!}{
\begin{tabular}{@{}lcccccc@{}}
\toprule
\multirow{2}{*}{\textbf{Method}}
& \multicolumn{2}{c}{\textbf{Seen}}
& \multicolumn{2}{c}{\textbf{Similar}}
& \multicolumn{2}{c}{\textbf{Novel}} \\
\cmidrule(lr){2-3}
\cmidrule(lr){4-5}
\cmidrule(l){6-7}
& \textbf{gIoU} & \textbf{cIoU}
& \textbf{gIoU} & \textbf{cIoU}
& \textbf{gIoU} & \textbf{cIoU} \\
\midrule
Qwen2.5-VL-7B~\cite{bai2025qwen2}
& 56.8 & 58.3
& 57.3 & 57.9
& 55.6 & 56.8 \\

RealVLG-R1~\cite{li2026realvlgr1}
& 88.0 & 88.5
& 83.4 & 84.2
& 84.6 & 85.4 \\

{RealVLG-R1 (GSPO)}~\cite{li2026realvlgr1}
& {89.0}
& {\textbf{89.6}}
& {86.4}
& {86.9}
& {\textbf{88.5}}
& {\textbf{88.9}} \\

\rowcolor{MoonwaterBlue!14}
\textbf{ThinkLoc}
& \textbf{89.3} & \textbf{89.6}
& \textbf{88.0} & \textbf{88.5}
& 85.1 & 85.8 \\

\bottomrule
\end{tabular}
\vspace{-1em}
}
\end{table}

\noindent\textbf{Benchmark settings.}
We evaluate ThinkLoc from three perspectives.
\textit{(i) Precise localization} assesses whether localization-space reasoning improves coordinate formation through referring expression comprehension (REC) and referring expression segmentation (RES).
\textit{(ii) Reasoning enhancement} integrates ThinkLoc into DeepEyes~\cite{zheng2025deepeyes} to investigate whether localization reasoning can further improve visual reasoning beyond grounding itself.
\textit{(iii) Real-world spatial understanding} evaluates ThinkLoc on RealVLG~\cite{li2026realvlgr1} and autonomous-driving scenarios, where precise spatial grounding is essential for perception and decision-making.

\begin{table*}[t]
\centering
\caption{
\textbf{ThinkLoc for tool-augmented visual reasoning.}
ThinkLoc can be integrated into tool-interleaved visual reasoning through
either task-specific training or lightweight tool-based correction.
$\dagger$ marks our reproduction of DeepEyes using its official
evaluation settings.
}
\label{tab:deepeyes}
\setlength{\tabcolsep}{14pt}
\resizebox{0.9\textwidth}{!}{%
\begin{tabular}{@{}l|ccc|ccc|ccc@{}}
\toprule
\multirow{2}{*}{\textbf{Method}}
& \multicolumn{3}{c|}{\textbf{$V^{*}$ Bench}}
& \multicolumn{3}{c|}{\textbf{HR-Bench 4K}}
& \multicolumn{3}{c}{\textbf{HR-Bench 8K}} \\
\cmidrule(lr){2-4}
\cmidrule(lr){5-7}
\cmidrule(l){8-10}
& Attr. & Spatial & Overall
& FSP & FCP & Overall
& FSP & FCP & Overall \\
\midrule

DeepEyes$^{\dagger}$~\cite{zheng2025deepeyes}
& 91.3 & 85.5 & 89.0
& 90.8 & 56.0 & 73.4
& 85.3 & 54.3 & 69.8 \\

\rowcolor{MoonwaterBlue!14}
(a) + \textbf{ThinkLoc} (Training)
& 91.3 & \textbf{88.2} & 90.1
& 90.5 & \textbf{56.8} & 73.6
& \textbf{86.5} & \textbf{57.5} & \textbf{72.0} \\

\rowcolor{MoonwaterBlue!14}
(b) + \textbf{ThinkLoc} (Corrector)
& \textbf{92.2} & \textbf{88.2} & \textbf{90.6}
& \textbf{91.3} & 56.8 & \textbf{74.1}
& 85.8 & 56.3 & 71.0 \\

\bottomrule
\end{tabular}%
}
\end{table*}

\begin{table*}[t]
\centering
\scriptsize
\setlength{\tabcolsep}{8pt}
\renewcommand{\arraystretch}{0.96}
\definecolor{ThinkLocPurple}{HTML}{EEE7F7}
\caption{
\textbf{Real-world driving case study.}
We evaluate ThinkLoc in challenging real-world traffic scenes, where visual targets are often small, distant, and densely distributed.
}
\label{tab:driving_results}

\resizebox{0.9\textwidth}{!}{%
\begin{tabular}{@{}l|ccc|ccc|ccc|cc@{}}
\toprule
\multirow{2}{*}{\textbf{Method}}
& \multicolumn{3}{c|}{\textbf{IoU@0.25}} & \multicolumn{3}{c|}{\textbf{IoU@0.50}} & \multicolumn{3}{c|}{\textbf{IoU@0.75}} & \multirow{2}{*}{\textbf{mIoU}} & \multirow{2}{*}{\textbf{Count}} \\
\cmidrule(lr){2-4}\cmidrule(lr){5-7}\cmidrule(lr){8-10}
& P & R & F1& P & R & F1& P & R & F1& & \\
\midrule

Qwen3-VL-8B& 66.97 & 45.45 & 54.15& 57.51 & 39.03 & 46.50& 33.23 & 22.55 & 26.87& 37.36 & 33.73 \\
w. GRPO & 76.05 & \textbf{79.48} & 77.73& 72.25 & \textbf{75.51} & 73.84& 57.69 & \textbf{60.29} & 58.96& 57.44 & 37.83 \\
\rowcolor{MoonwaterBlue!14}
\textbf{ThinkLoc}& \textbf{87.43} & 72.35 & \textbf{79.18}& \textbf{84.28} & 69.74 & \textbf{76.32}& \textbf{71.10} & 58.84 & \textbf{64.39}& \textbf{61.78} & \textbf{46.02} \\
\bottomrule
\end{tabular}%
}
\vspace{-1em}
\end{table*}

\noindent\textbf{Training details.}
ThinkLoc is built upon Qwen2.5-VL-7B~\cite{bai2025qwen2} and Qwen3-VL-8B~\cite{bai2025qwen3} and trained on NVIDIA A800 80GB GPUs. Training consists of two stages. For SFT, reasoning trajectories are automatically constructed from box annotations through our data pipeline. The tokenizer vocabulary is extended with localization-action tokens, with token embeddings and the LM head kept trainable. LoRA~\cite{hu2021lora} is applied with $r=64$ and $\alpha=128$. During reinforcement learning, E$^2$RPO is implemented using \texttt{verl}~\cite{sheng2024verl}, using a batch size of 16 and 8 rollouts per prompt. We use a learning rate of $10^{-6}$, weight decay of $0.01$, and KL coefficient of $0.01$. The edge-evidence coefficient is linearly warmed up during the first 100 steps. We score the boxes returned by the generated trajectory, using the
state after the last valid action if decoding is truncated.

\subsection{Main Results}

\vspace{2pt}
\noindent\textbf{Precise grounding and segmentation transfer.}
As shown in Tab.~\ref{tab:rec}, ThinkLoc consistently improves REC performance, with average gains of \textbf{+2.6} and \textbf{+2.1} points over Qwen2.5-VL-7B and Qwen3-VL-8B, respectively, at $\mathrm{Acc}@0.5$.
At the stricter IoU threshold of 0.9, ThinkLoc-7B gains \textbf{+6.5} points over Qwen2.5-VL-7B, averaged across the three dataset-level split means.
These results suggest that explicit localization reasoning improves boundary accuracy beyond correctly identifying the referred target.
Moreover, as shown in Tab.~\ref{tab:res}, using ThinkLoc-predicted boxes as prompts for SAM~\cite{sam} yields competitive segmentation results without segmentation-specific training, indicating that improved coordinate accuracy can also benefit dense segmentation.

\noindent\textbf{Enhancing tool-augmented visual reasoning.}
Beyond improving grounding itself, we investigate whether explicit localization reasoning can enhance broader visual reasoning.
As shown in Tab.~\ref{tab:deepeyes}, we integrate ThinkLoc into DeepEyes in two settings.
In the setting (a), ThinkLoc is first trained with a dedicated localization reasoning stage before the DeepEyes pipeline, enabling localization reasoning to be incorporated into visual reasoning.
This integration improves HR-Bench 8K~\cite{wang2025divide} by \textbf{+2.2}.
Moreover, when applied as a plug-and-play corrector to a frozen DeepEyes model (b), ThinkLoc further improves $V^{*}$ Bench~\cite{wu2024v} by \textbf{+1.6}, demonstrating its potential as a generalizable localization component for existing visual reasoning agents without additional retraining.

\noindent\textbf{Generalization to real-world manipulation grounding.}
Precise localization is critical for robotic manipulation, where grounding errors can affect downstream object interactions.
We evaluate ThinkLoc on RealVLG~\cite{li2026realvlgr1}, a real-world grounding benchmark covering diverse scenarios.
Using less than one-third of the original training data, ThinkLoc outperforms RealVLG-R1 (GRPO) across all splits, with the largest gains of \textbf{+4.6 gIoU} and \textbf{+4.3 cIoU} on Similar.
These results demonstrate the effectiveness of ThinkLoc for precise grounding in challenging real-world settings.

\noindent\textbf{Real-world driving case study.}
We deploy ThinkLoc in a challenging autonomous-driving annotation setting, focusing on traffic-sign grounding where targets are small, distant, and densely distributed, making precise localization difficult.
Evaluated on a real-world annotation set with 2,805 images and 11,131 annotated objects, ThinkLoc outperforms the GRPO baseline following the VisionReasoner~\cite{liu2026visionreasoner} training recipe, achieving gains of up to \textbf{+5.43 F1} and \textbf{+4.34 mIoU}.
These results demonstrate the potential of localization evolution for generating high-quality annotations by enabling box correction and redundant prediction removal.

\begin{figure*}[t]
  \centering
   \includegraphics[width=\linewidth]{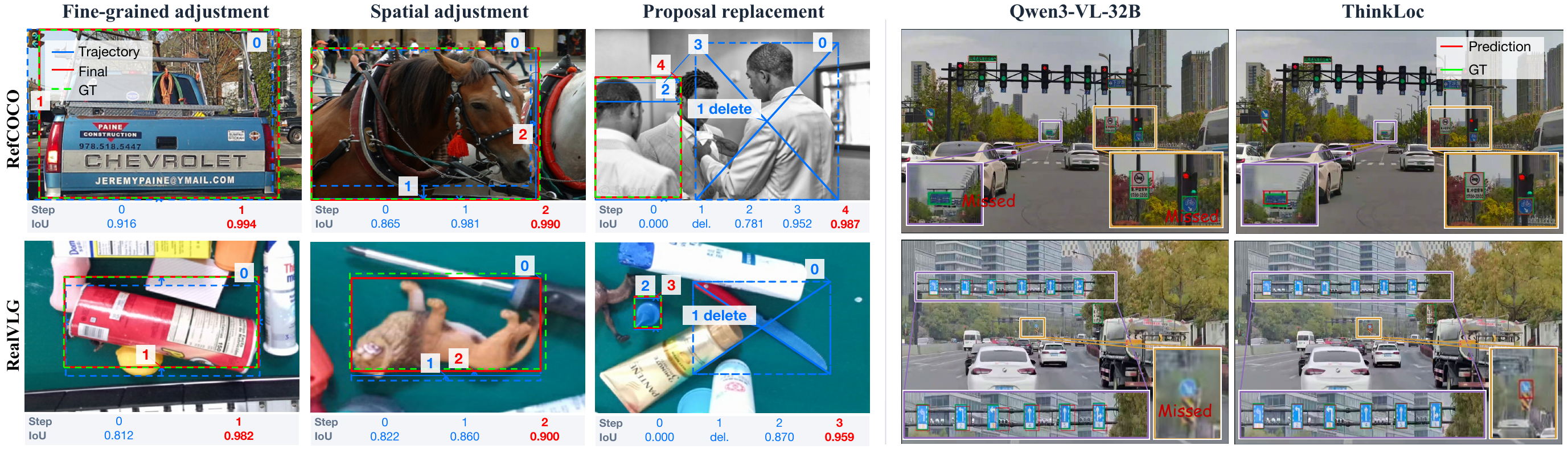}
   \caption{\textbf{Qualitative results.} ThinkLoc corrects both imprecise boundaries and incorrect target selections (\textbf{left}), while reducing missed targets and improving box alignment in driving scenes (\textbf{right}).}
   \label{fig:qualitative}
\vspace{-1em}
\end{figure*}

\subsection{Ablation Studies and Analysis}
\label{sec:ablation}

\vspace{2pt}
\noindent\textbf{Representing localization primitives.}
Fig.~\ref{fig:rethink} shows that relative updates reduce coordinate
error more often than absolute-coordinate regeneration.
On the 2,573-sample RefCOCOg val subset~\cite{liu2026visionreasoner}, raw pixel offsets
raise Acc@0.9 from 52.7\% to 54.4\% and reduce average correction
steps from 4.2 to 3.4 (Tab.~\ref{tab:action_representation}).
Geometrically spaced move tokens cover large displacements with a
compact vocabulary and retain fine steps near zero, further raising
Acc@0.9 to 56.3\% and reducing the average to 2.2 steps.
With a factor of two between adjacent levels, the planner's largest
non-overshooting move removes over half of a boundary residual
within the representable range (Supplementary Sec.~7.4).

\vspace{2pt}
\noindent\textbf{Single-trajectory vs. multi-turn localization.}
Fig.~\ref{fig:rethink} shows that multi-turn interaction improves
localization in early rounds, with diminishing gains and occasional
degradation in later rounds. ThinkLoc performs successive coordinate
updates within a single autoregressive trajectory using a shared visual
context. On RefCOCOg, ThinkLoc improves Acc@0.9 by
\textbf{3.1} percentage points and reduces inference latency by
\textbf{46\%} relative to the multi-turn baseline.
Supplementary Sec.~\ref{sec:latency} describes the latency measurement setup.

\begin{table}[t]
\centering
\scriptsize
\setlength{\tabcolsep}{6pt}
\renewcommand{\arraystretch}{0.98}
\caption{%
  \textbf{Evidence masking ablation.}
  Results on the fixed RefCOCOg validation subset.
}
\label{tab:boundary_mask_ablation}
\resizebox{\linewidth}{!}{%
\begin{tabular}{lcc}
\toprule
\textbf{Evidence strategy}
& \textbf{Acc@0.5} $\uparrow$
& \textbf{Acc@0.9} $\uparrow$ \\
\midrule
Route-level RL (no evidence credit) & 85.9 & 55.3 \\
Random masking                     & 85.8 & 55.7 \\
Interior masking                   & 86.2 & 55.7 \\
\rowcolor{MoonwaterBlue!14}
Boundary-focused masking           & \textbf{86.4} & \textbf{56.3} \\
\bottomrule
\end{tabular}%
}
\vspace{-0.5em}
\end{table}

\begin{table}[t]
\centering
\scriptsize
\setlength{\tabcolsep}{10pt}
\renewcommand{\arraystretch}{0.98}
\caption{\textbf{Localization action representation.}
Results on the same 2,573-sample RefCOCOg validation subset.}
\label{tab:action_representation}
\resizebox{\linewidth}{!}{%
\begin{tabular}{lcc}
\toprule
\textbf{Representation}
& \textbf{Avg. steps} $\downarrow$
& \textbf{Acc@0.9} $\uparrow$ \\
\midrule
Absolute coordinates & 4.2 & 52.7 \\
Raw pixel offsets    & 3.4 & 54.4 \\
\rowcolor{MoonwaterBlue!14}
Geometric move tokens & \textbf{2.2} & \textbf{56.3} \\
\bottomrule
\end{tabular}%
}
\vspace{-1.5em}
\end{table}

\vspace{3pt}
\noindent\textbf{Boundary evidence for precise localization.}
Under the same SFT initialization and RL training budget,
boundary-focused masking achieves 56.3\% Acc@0.9, compared with
55.3\% for route-level RL without evidence credit and 55.7\%
for either random or interior masking
(Tab.~\ref{tab:boundary_mask_ablation}).
The gain over both masking controls suggests that the placement of
the mask matters when assigning evidence credit to coordinate corrections.
Supplementary Sec.~\ref{sec:action_evidence_dependence} analyzes how masking affects action likelihoods.

\begin{figure}[t]
    \centering
    \includegraphics[width=0.95\linewidth]{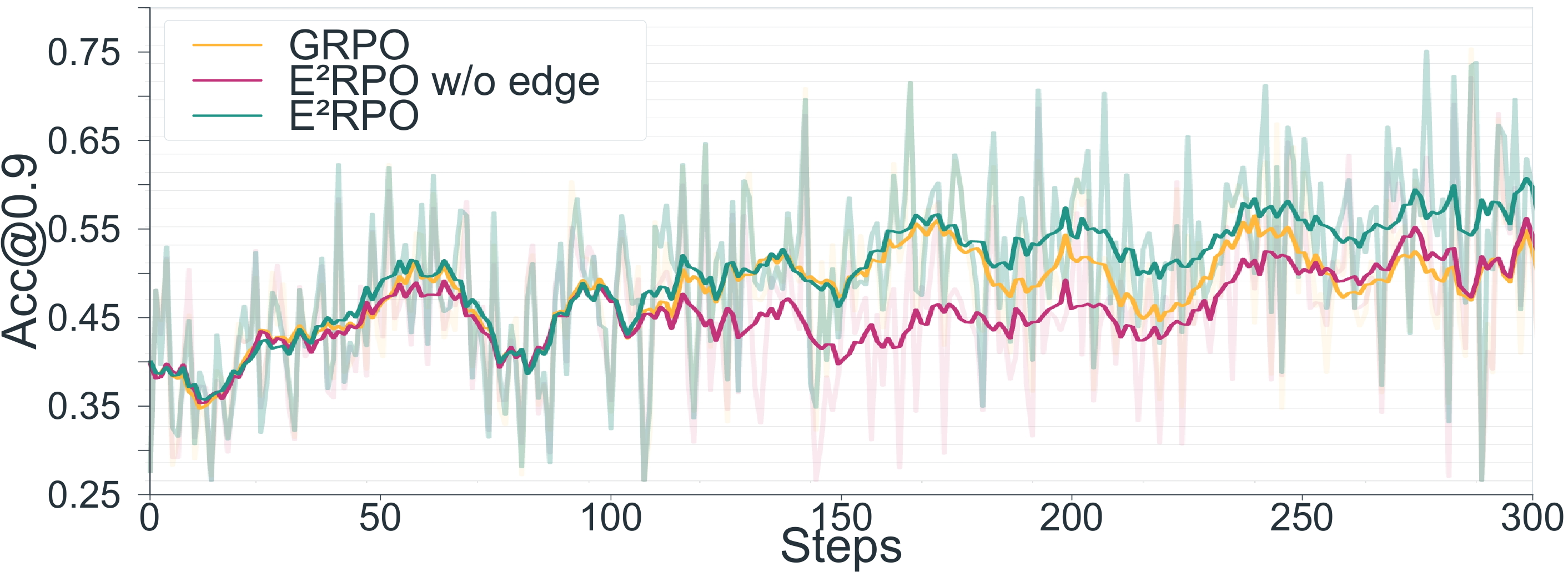}
\caption{\textbf{Optimization dynamics for precise localization.} E$^2$RPO achieves higher late-stage accuracy, demonstrating the benefit of edge-evidence attribution.}
    \label{fig:optimization_curve}
    \vspace{-1em}
\end{figure}

\vspace{3pt}
\noindent\textbf{Optimization dynamics.}
Fig.~\ref{fig:optimization_curve} compares the training dynamics of GRPO, route-level optimization, and E$^2$RPO under $\mathrm{Acc}@0.9$.
While all three exhibit similar early trends, E$^2$RPO achieves higher accuracy in later training.
Route-level optimization alone offers less consistent gains over GRPO, highlighting the benefit of edge-evidence attribution.
These results suggest that boundary-aware optimization improves precise localization beyond geometric credit alone.

\vspace{3pt}
\noindent\textbf{Qualitative results.}
Fig.~\ref{fig:qualitative} illustrates how semantic reasoning and coordinate corrections jointly evolve in ThinkLoc.
When the target is correctly identified, localization actions adjust the initial prediction for precise boundary alignment.
When the initial prediction targets the wrong object, semantic reasoning identifies the error and guides the model to discard the incorrect localization and establish a new one.
Driving examples demonstrate these capabilities in challenging scenes, where one-shot predictions often miss targets or produce inaccurate boundaries.
By reasoning over and correcting intermediate localization hypotheses, ThinkLoc recovers missed targets and improves boundary precision.

\section{Conclusion}
This work revisits visual grounding from the perspective of reasoning, showing that precise localization requires more than semantic understanding alone.
By introducing ThinkLoc, we demonstrate that localization can be progressively formed, corrected, and optimized within a reasoning trajectory through explicit spatial actions.
The consistent improvements across grounding, visual reasoning, and real-world scenarios suggest that integrating task-critical variables into the reasoning process is a promising direction for building more capable multimodal systems.

\clearpage

\clearpage
\raggedbottom
{
    \small
    \bibliographystyle{ieeenat_fullname}
    \bibliography{main}
}

\clearpage
\setcounter{page}{1}
\maketitlesupplementary

\setcounter{section}{5}  %
\setcounter{figure}{7}   %
\setcounter{table}{7}    

\section{Implementation Details}

\subsection{Training and Optimization.}
\label{sec:e2rpo_configuration}
For SFT, we fine-tune Qwen2.5-VL-7B and Qwen3-VL-8B for one epoch, using learning rates of $5\times10^{-5}$ and $10^{-4}$, respectively, with an effective batch size of 128. 
For E$^2$RPO, we set $(\lambda_0,\lambda_{\mathrm{final}},\lambda_{\mathrm{proc}})=(1,4,4)$ and $(\lambda_{\mathrm{dir}},\lambda_{\mathrm{prog}})=(0.6,0.4)$. The grounding RL stage runs for one epoch.
Response advantages are normalized across rollouts for each prompt, while route advantages are normalized across all active routes pooled from those rollouts, excluding padded entries.
We use $\epsilon=10^{-6}$ for normalization and $\epsilon_c=0.2$ for both clipped policy objectives.
For evidence attribution, we use the \texttt{sample\_union} setting and a bounded gate $g(E)$, taking values $1.0$, $1.1$, and $1.25$ for $E<0.30$, $0.30\leq E<0.75$, and $E\geq0.75$, respectively. The evidence-bonus weight increases linearly to $0.1$ over the first 100 training steps, following $\lambda_s=0.1\min(s/100,1)$.

\subsection{Datasets and Evaluation}

\noindent\textbf{Referring Expression Grounding.}
We construct 135K SFT trajectories from RefCOCO/+/g~\cite{mao2016refcocog,kazemzadeh2014refcoco}. A frozen Qwen2.5-VL-7B generates initial localizations, executable actions are derived from box annotations, and Qwen3-VL-Plus provides action-aligned reasoning. For RL, we use the 7K grounding samples adopted by VisionReasoner~\cite{liu2026visionreasoner}, covering single-target and multi-instance grounding.

\noindent\textbf{RealVLG.}
We use less than one-third of the official RealVLG training split~\cite{li2026realvlgr1} across both SFT and RL. We construct cold-start trajectories from this subset and sample 9K examples for subsequent policy optimization. Both stages follow the same localization-action formulation and optimization procedure as the referring expression experiments. Evaluation uses the official splits and metrics. 

\noindent\textbf{Autonomous Driving.}
We evaluate ThinkLoc on challenging driving scenes containing small, distant, and densely distributed objects, including traffic signs, accident vehicles, and road obstacles. 
We train ThinkLoc on Qwen3-VL-8B using 67,222 images from 1,646 scenes with approximately 287.6K annotated boxes.
A separate validation split is used for model selection. The held-out test set contains 70 scenes, 2,805 images, and 11,131 annotated objects, with no scene overlap across training, validation, and testing. We train a GRPO baseline using the same data and backbone for controlled comparison.

\begin{table}[t]
    \centering
    \caption{%
        \textbf{Ablation of reward components in E$^2$RPO.}
        Results are reported on RefCOCOg.
    }
    \label{tab:reward_ablation}
    \setlength{\tabcolsep}{17pt}
    \resizebox{\columnwidth}{!}{%
        \begin{tabular}{ccc|cc}
            \toprule
            \multicolumn{3}{c|}{\textbf{Reward Components}} &
            \multicolumn{2}{c}{\textbf{RefCOCOg}} \\
            \cmidrule(lr){1-3}\cmidrule(lr){4-5}
            $R^0$ & $R^T$ & $R^{\mathrm{proc}}$ &
            \textbf{Acc@0.5} $\uparrow$ & \textbf{Acc@0.9} $\uparrow$ \\
            \midrule
            \ding{52} & \ding{52} &           & 85.9 & 55.2 \\
                      & \ding{52} & \ding{52} & 83.2 & \textbf{56.4} \\
            \rowcolor{MoonwaterBlue!14}
            \ding{52} & \ding{52} & \ding{52} & \textbf{86.4} & 56.3 \\
            \bottomrule
        \end{tabular}%
    }
\end{table}

\vspace{4pt}
\noindent\textbf{Evaluation Protocol.}
The main results in Tab.~\ref{tab:rec} are evaluated on the full referring-expression splits, with Tab.~\ref{tab:rec}(b) reporting split-averaged accuracy at different IoU thresholds.
For component ablations, we instead use a fixed instance-level subset of RefCOCOg val to reduce evaluation costs.
The original validation split contains 1,300 images, 2,573 unique referents, and 4,896 referring expressions.
We retain one expression per referent, yielding 2,573 evaluation samples.
All ablation variants are evaluated on this identical subset, ensuring consistent comparisons.

\subsection{Error Analysis Protocol}
\label{app:error_analysis}
Figure~1 reports the distribution of failed predictions on ReasonSeg-val and RefCOCO-val$^{*}$, with one expression per image in the latter. Percentages are computed over failed predictions for each model. A Qwen3-VL-based multimodal evaluator examines the image, referring expression, and generated reasoning to assess whether the described object attributes and spatial relations are visually supported. We supplement these judgments with manual spot-checks. Failures with factually consistent reasoning but incorrect localization are classified as localization errors, while incorrect visual descriptions are classified as reasoning errors. Malformed outputs and generation failures form the remaining category. This descriptive analysis highlights a gap between factual consistency in verbalized descriptions and localization accuracy, motivating explicit localization reasoning.

\section{More Results and Discussion}

\subsection{Reward Design of E\texorpdfstring{$^2$}{2}RPO}
\label{app:e2rpo_ablation}
A localization trajectory can achieve substantial geometric progress because it starts from a poor prediction. Rewarding progress alone may favor large corrections without ensuring reliable localization. Tab.~\ref{tab:reward_ablation} reflects this trade-off: removing the initial reward $R^0$ slightly increases Acc@0.9 from 56.3 to 56.4, but reduces Acc@0.5 from 86.4 to 83.2. Conversely, removing the process reward $R^{\mathrm{proc}}$ lowers Acc@0.9 to 55.2. The initial reward encourages accurate starting localizations, while the process reward promotes effective coordinate updates. Together with the terminal reward, they balance localization quality and progress throughout the trajectory.

\begin{figure*}[t]
  \centering
   \includegraphics[width=\linewidth]{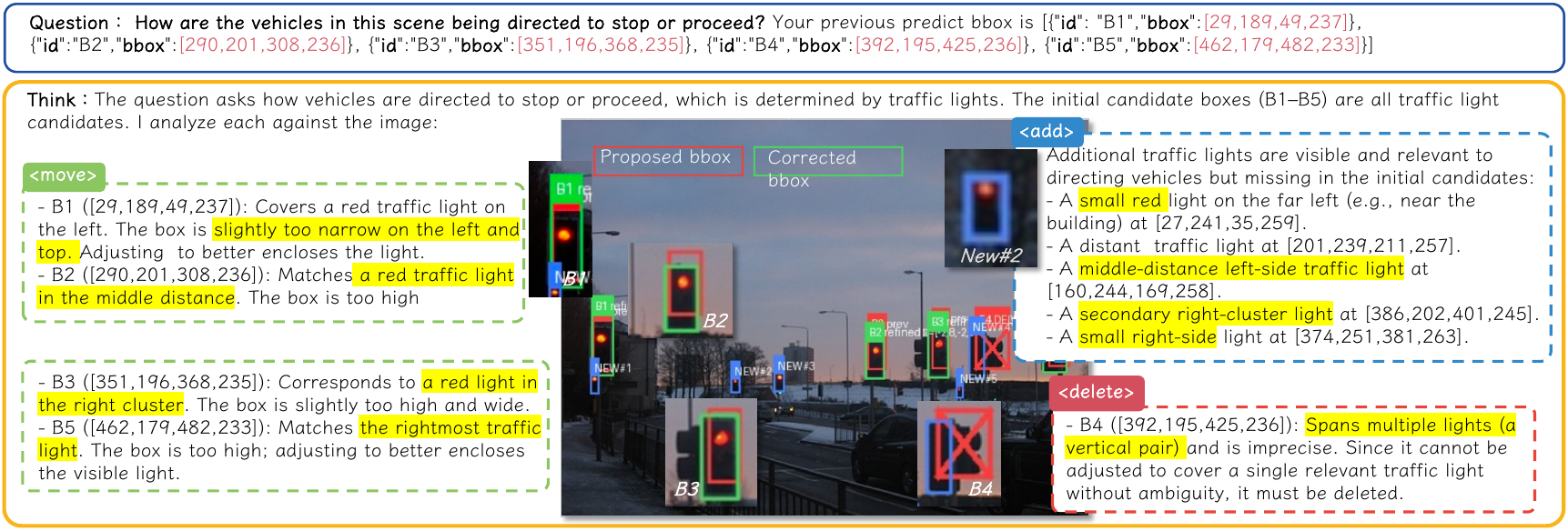}
   \caption{\textbf{Example of a localization correction sample constructed by our data pipeline.}
Each sample explicitly reasons about localization errors and the required corrections, paired with executable actions and the final precise localization result.}
   \label{fig:dataset_example}
   \vspace{-1em}
\end{figure*}

\begin{table}[t]
    \centering
\caption{\textbf{Trajectory supervision and policy optimization}. The direct-coordinate baseline uses matched training budgets.}
    \label{tab:training_stages}
    \small
    \setlength{\tabcolsep}{18pt}
    \renewcommand{\arraystretch}{1.06}
    \resizebox{\columnwidth}{!}{%
        \begin{tabular}{lcc}
            \toprule
            \multirow{2}{*}{\textbf{Training Stage}}
                & \multicolumn{2}{c}{\textbf{RefCOCOg}} \\
            \cmidrule(lr){2-3}
                & \textbf{Acc@0.5} $\uparrow$
                & \textbf{Acc@0.9} $\uparrow$ \\
            \midrule
            Base & 84.1 & 52.0 \\
            + Trajectory SFT & 85.3 & 53.6 \\
            + Route-level RL (w/o Edge) & 85.9 & 55.3 \\
            \rowcolor{MoonwaterBlue!14}
            + \textbf{E$^2$RPO} & \textbf{86.4} & \textbf{56.3} \\
            \midrule
            \textcolor{gray}{Direct-coordinate SFT + GRPO}
                & \textcolor{gray}{85.4}
                & \textcolor{gray}{52.8} \\
            \bottomrule
        \end{tabular}%
    }
    \vspace{-1em}
\end{table}

\subsection{Trajectory Supervision vs. Policy Optimization}
\label{app:training_stages}
Learning to generate localization trajectories and learning to make effective corrections serve different purposes. Trajectory SFT teaches the model to interleave linguistic reasoning with executable actions, improving Acc@0.5 from 84.1 to 85.3 and Acc@0.9 from 52.0 to 53.6 (Tab.~\ref{tab:training_stages}). However, imitation alone does not directly account for the geometric outcomes of individual corrections. Route-level RL addresses this by assigning credit to localization decisions, raising Acc@0.9 to 55.3. Incorporating boundary-evidence attribution further improves it to 56.3. These results show how trajectory supervision establishes the reasoning process, while geometric and evidence-aware optimization improve the quality of its coordinate decisions.

\subsection{Reasoning through Language and Actions}
In ThinkLoc, grounding actions serve as reasoning primitives that progressively revise a localization hypothesis.
Each action updates the current localization hypothesis, allowing subsequent spatial decisions to build on earlier ones without verbalizing every step.
Linguistic reasoning complements these updates by connecting target semantics and visual evidence to specific actions.
For example, imprecise boundaries call for adjusting the current box, whereas an incorrect target hypothesis calls for replacing it.

\begin{table}[t]
    \centering
    \caption{
    \textbf{Textual guidance for action reasoning.}
    All variants perform action reasoning, with no text,
    generic text, or localization-aligned text.
    Average correction steps are reported on RefCOCOg.
    }
    \label{tab:reasoning_form}

    \setlength{\tabcolsep}{1pt}
    \renewcommand{\arraystretch}{1.10}
    \resizebox{\columnwidth}{!}{
        \begin{tabular}{lccc|c}
            \toprule
            \multirow{2}{*}{\textbf{Reasoning Form}}
                & \multicolumn{3}{c|}{\textbf{RefCOCOg}}
                & \textbf{ReasonSeg} \\
            \cmidrule(lr){2-4}
            \cmidrule(lr){5-5}
                & \textbf{Acc@0.5} $\uparrow$
                & \textbf{Acc@0.9} $\uparrow$
                & \textbf{Avg. steps} $\downarrow$
                & \textbf{gIoU} $\uparrow$ \\
            \midrule
            Action reasoning only
                & 85.2 & 55.8 &2.8 & 62.3 \\
            + Generic text
                & 85.4 & 55.4 &2.3 & 62.5 \\
            \rowcolor{MoonwaterBlue!14}
            \textbf{+ Localization-aligned text}
                & \textbf{86.4}
                & \textbf{56.3}
                & \textbf{2.2}
                & \textbf{64.6} \\
            \bottomrule
        \end{tabular}
    }
    \vspace{-0.5em}
\end{table}

\begin{table}[t]
    \centering
\caption{%
    \textbf{Correction dynamics.}
    Directional accuracy, relative magnitude, and positive
    geometric gain across stages.
}
    \label{tab:correction_dynamics}

    \setlength{\tabcolsep}{16pt}
    \renewcommand{\arraystretch}{1.10}
    \resizebox{\columnwidth}{!}{%
        \begin{tabular}{lccc}
            \toprule
            \textbf{Current IoU}
                & \textbf{Dir. Acc.}
                & $\|\delta\|_{\mathrm{rel}}$ (\%)
                & $P(G>0)$ (\%) \\
            \midrule
            $[0.3, 0.5)$  & 85.0 & 11.44 &  86.7 \\
            $[0.5, 0.7)$  & 86.9 &  9.18 &  96.6 \\
            $[0.7, 0.9)$  & 86.9 &  5.13 &  97.5 \\
            $[0.9, 0.95)$ & 85.4 &  1.54 & 100.0 \\
            \bottomrule
        \end{tabular}%
    }
    \vspace{-1em}
\end{table}

We investigate both forms of reasoning by varying linguistic guidance while retaining the same executable action reasoning across variants (Tab.~\ref{tab:reasoning_form}). ThinkLoc with actions alone achieves 55.8\% Acc@0.9 on RefCOCOg, supporting the role of grounding actions in coordinate reasoning. Adding generic CoT shortens trajectories but lowers Acc@0.9 to 55.4\%. In ThinkLoc, localization-aligned thoughts connect visual discrepancies to actions, improving Acc@0.5 by 1.2 points and ReasonSeg gIoU by 2.3 points, while raising Acc@0.9 to 56.3\% and reducing average correction steps from 2.8 to 2.2. These results suggest that linguistic reasoning is most useful when it informs the executable spatial decisions through which localization evolves.

\subsection{Why Geometrically Spaced Move Tokens?}
\label{app:geometric_move}
Correcting a coarse localization and aligning a nearly accurate boundary require movements at different scales. As shown in Tab.~\ref{tab:correction_dynamics}, directional accuracy remains around 85-87\% across IoU ranges, while relative movement magnitude decreases from 11.44\% to 1.54\%. The proportion of updates with positive geometric gain also increases. These observations suggest that precise localization increasingly depends on choosing appropriate correction magnitudes as the remaining error shrinks.

Geometrically spaced move tokens accommodate these different scales with a compact vocabulary. Let $q_k=\epsilon\beta^{k-1}$, $k=1,\ldots,K$, denote the positive displacement levels. We use $\epsilon=0.003$, $\beta=2$, and $K=9$, yielding $2K+1=19$ signed and zero-displacement tokens with a maximum normalized displacement of $q_K=0.768$. The maximum displacement grows exponentially with $K$, while the minimum resolution remains $\epsilon$. This spacing also bounds the residual error of a non-overshooting update. For a normalized boundary residual $\epsilon\leq |r_t|\leq q_K$, selecting the largest same-direction displacement $d_t$ that does not overshoot gives $d_t\leq |r_t|<\beta d_t$. Measured using the same normalization scale, the remaining error satisfies
\begin{equation}
|r_t^{+}|=|r_t|-d_t<\left(1-\frac{1}{\beta}\right)|r_t|.
\end{equation}
With $\beta=2$, such an update removes more than half of the remaining boundary error. This bound describes the available action scales, not a guarantee on the learned policy.

The empirical results in Tab.~\ref{tab:action_representation} of the main paper support this design: geometric move tokens achieve higher Acc@0.9 with fewer correction steps than raw offsets and absolute-coordinate regeneration. Together, these findings explain how a compact action vocabulary can accommodate both large coordinate changes and precise boundary adjustments.

\begin{table}[t]
    \centering
\caption{\textbf{Cross-backbone generalization.} Acc@0.5 (\%) after refining predictions with ThinkLoc. Proposal models remain frozen.}
\label{tab:cross_backbone_rec}

    \small
    \setlength{\tabcolsep}{8pt}
    \renewcommand{\arraystretch}{1.06}
    \resizebox{\columnwidth}{!}{%
        \begin{tabular}{lcccc}
            \toprule
            \multirow{2}{*}{\textbf{Backbones}}
                & \textbf{RefCOCO}
                & \textbf{RefCOCO+}
                & \textbf{RefCOCOg}
                & \multirow{2}{*}{\textbf{Avg.}} \\
            \cmidrule(lr){2-2}\cmidrule(lr){3-3}\cmidrule(lr){4-4}
                & \textbf{Test-A} & \textbf{Test-A} & \textbf{Test} & \\
            \midrule
            Qwen2-VL-7B~\cite{wang2024qwen2}
                & 92.4 & 90.2 & 88.0 & 90.2 \\
            \rowcolor{MoonwaterBlue!14}
            \quad + ThinkLoc
                & 94.3 & 92.1 & 90.2 & 92.2 \\
            InternVL3-8B~\cite{zhu2025internvl3}
                & 93.1 & 91.1 & 89.4 & 91.2 \\
            \rowcolor{MoonwaterBlue!14}
            \quad + ThinkLoc
                & 94.5 & 92.4 & 90.8 & 92.6 \\
            \bottomrule
        \end{tabular}%
    }
    \vspace{-1em}
\end{table}

\subsection{Plug-and-Play Improvement across VLMs}

Explicit localization hypotheses provide a shared interface for reusing ThinkLoc across VLMs. Given an image, a query, and predictions from an off-the-shelf model, ThinkLoc reasons over the proposed spatial hypotheses and revises them through grounding actions. These actions support both boundary refinement and target reassessment, allowing localization reasoning to continue beyond the initial prediction. The proposal model remains unchanged, while ThinkLoc serves as an external localization reasoner.

We evaluate this capability using predictions from Qwen2-VL-7B~\cite{wang2024qwen2} and InternVL3-8B~\cite{zhu2025internvl3}. As shown in Tab.~\ref{tab:cross_backbone_rec}, ThinkLoc improves their average accuracy from 90.2 to 92.2 and from 91.2 to 92.6, respectively. The gains across both backbones support the transferability of localization correction through this shared spatial interface. By separating proposal generation from subsequent localization reasoning, ThinkLoc enables existing VLMs to benefit from a dedicated correction policy without retraining the proposal model.

\begin{figure*}[t]
    \centering
    \includegraphics[width=\linewidth]{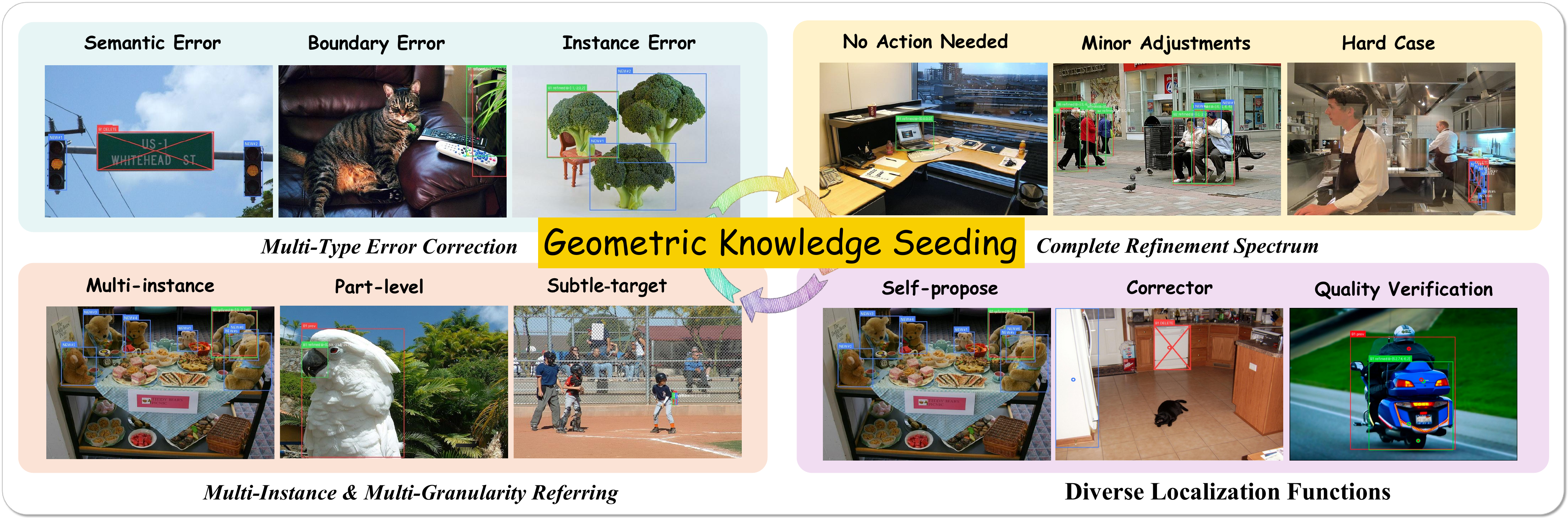}
    \caption{
    \textbf{Richer supervision mined from grounding data.}
    Starting from standard target-box annotations, trajectory construction extracts substantially richer process supervision for localization reasoning.
    }

    \label{fig:data_diversity}
    \vspace{-1em}
\end{figure*}

\begin{table}[t]
    \centering
    \caption{%
        \textbf{Inference efficiency.}
        ThinkLoc performs localization reasoning with a single visual encoding.
    }
    \label{tab:inference_efficiency}

    \setlength{\tabcolsep}{12pt}
    \renewcommand{\arraystretch}{1.10}
    \resizebox{\columnwidth}{!}{%
        \begin{tabular}{lcc}
            \toprule
            \textbf{Method}
                & \textbf{Avg. Visual Encodings}~$\downarrow$
                & \textbf{Latency (s)}~$\downarrow$ \\
            \midrule
            Qwen2.5-VL-7B & 1.0 & 1.90 \\
            Qwen3-VL-8B   & 1.0 & 2.47 \\
            Multi-turn    & 2.4 & 6.07 \\
            \rowcolor{MoonwaterBlue!14}
            \textbf{ThinkLoc-7B (Ours)} & \textbf{1.0} & \textbf{3.28} \\
            \rowcolor{MoonwaterBlue!14}
            \textbf{ThinkLoc-8B (Ours)} & \textbf{1.0} & \textbf{3.92} \\
            \bottomrule
        \end{tabular}%
    }
\end{table}

\subsection{Inference Latency Measurement.}
\label{sec:latency}
We measure inference latency on RefCOCOg using NVIDIA A800 80GB GPUs and Hugging Face Transformers (BF16, FlashAttention-2), with a per-GPU batch size of 4 and a maximum generation length of 1,024 tokens.
Tab.~\ref{tab:inference_efficiency} reports latency and the average number of visual encodings for the backbone models, multi-turn baseline, and ThinkLoc.
Compared with multi-turn localization, ThinkLoc improves Acc@0.9 by 3.1 points while reducing latency by 46.0\% (Tab.~\ref{tab:iterative_comparison}).
The analysis of action likelihoods under visual masking is presented in Sec.~\ref{sec:action_evidence_dependence}.

\subsection{Adaptive Stopping.}
ThinkLoc treats stopping as a localization decision, generating
$\texttt{<end>}$ when further corrections are deemed unnecessary.
As shown in Tab.~\ref{tab:adaptive_localization}, 94.1\% of
predictions with an initial IoU $\geq 0.95$ terminate directly,
while less accurate predictions receive more correction steps
on average.
This behavior adapts the refinement effort to localization quality.
In Fig.~\ref{fig:qual_success_refinement}, a prediction already
satisfying Acc@0.5 is further refined from 0.646 to 0.992 IoU,
illustrating the value of continued refinement beyond
conventional Acc@0.5 evaluation.

\begin{table}[t]
    \centering
    \caption{%
        {%
            \textbf{Adaptive localization behavior.}
            Stopping decisions vary with initial localization quality.%
        }%
    }
    \label{tab:adaptive_localization}

    \setlength{\tabcolsep}{21pt}
    \renewcommand{\arraystretch}{1.10}
    \resizebox{\columnwidth}{!}{%
        \begin{tabular}{lcc}
            \toprule
            \textbf{Initial IoU}
                & \textbf{Direct Stop (\%)} $\uparrow$
                & \textbf{Avg. Steps} $\downarrow$ \\
            \midrule
            $< 0.5$       & 12.0          & 3.64 \\
            $[0.5, 0.95)$ & 48.0          & 2.20 \\
            $\geq 0.95$   & \textbf{94.1} & \textbf{1.06} \\
            \rowcolor{MoonwaterBlue!14}
            \textbf{Overall} & \textbf{52.2} & \textbf{2.20} \\
            \bottomrule
        \end{tabular}%
        \vspace{-1em}
    }
\end{table}

\subsection{Evidence Dependence by Stage}
\label{sec:action_evidence_dependence}
Establishing a target hypothesis and correcting its boundaries involve different visual decisions. We study their evidence dependence using a trajectory-SFT checkpoint before E$^2$RPO optimization. For 299 paired targets, we evaluate initial proposal generation and subsequent \texttt{<move>} actions under area-matched interior and boundary masking, keeping the preceding history fixed. Evidence dependence is measured by the mean action-token log-likelihood drop, with $\Delta E=E_{\mathrm{bd}}-E_{\mathrm{int}}$ indicating relative boundary sensitivity.
Tab.~\ref{tab:action_evidence_dependence} shows a shift from interior-sensitive initial proposals ($\Delta E=-0.1407$) to boundary-sensitive \texttt{<move>} actions ($\Delta E=+0.2277$), a paired increase of $0.3684$ nats/token. This contrast suggests that identifying a target and refining its boundaries draw on different visual evidence, motivating boundary-focused evidence credit for spatial corrections in E$^2$RPO. Table~6 of the main paper further supports the optimization benefit of this design.

\begin{table}[t]
\centering
\caption{\textbf{Evidence dependence across localization stages.} Initial proposals and subsequent movements are evaluated on 299 paired targets using area-matched masks. Scores are mean action-token log-likelihood drops (nats/token).}
\label{tab:action_evidence_dependence}
\small
\setlength{\tabcolsep}{16pt}
\resizebox{\columnwidth}{!}{%
\begin{tabular}{lccc}
\toprule
\textbf{Action} & $\boldsymbol{E_{\mathrm{int}}}$ & $\boldsymbol{E_{\mathrm{bd}}}$ & $\boldsymbol{\Delta E}$ \\
\midrule
Initial proposal & 0.2024 & 0.0617 & $-0.1407$ \\
\texttt{<move>} & 0.2297 & 0.4574 & $+0.2277$ \\
\bottomrule
\end{tabular}%
}
\vspace{-1em}
\end{table}

\section{Data Curation Details}
\label{app:trajectory_construction}

\subsection{Densifying Grounding Supervision}

Conventional grounding data provide sparse supervision: each sample specifies the target location but leaves the process of reaching and correcting it unobserved.
Our construction unfolds a single annotation into intermediate localization hypotheses, executable actions, and action-aligned reasoning.
This turns final-only supervision into trajectory-level supervision over localization errors and the decisions needed to correct them, increasing the information density of existing data without additional manual annotation.

As shown in Fig.~\ref{fig:data_diversity}, model-generated starting predictions further expose diverse localization failures beyond simple boundary errors.
Executable trajectories convert these naturally occurring failures into learnable correction and recovery behaviors, covering the localization process from hypothesis formation and revision to determining when the prediction is sufficiently accurate.

\begin{figure*}[t]
    \centering
    \includegraphics[width=\textwidth]{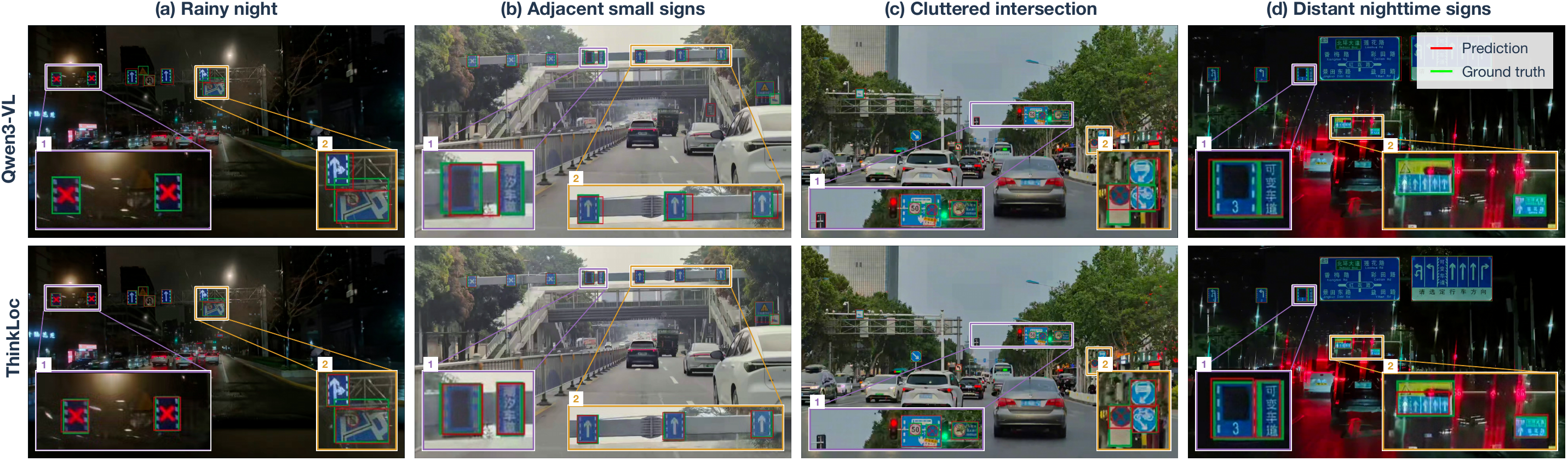}
    \caption{
    \textbf{Localization in challenging autonomous-driving scenes.}
    Compared with Qwen3-VL, ThinkLoc recovers missed signs and
    improves boundary alignment across rainy nights, adjacent small
    targets, cluttered intersections, and distant nighttime objects.
    Paired enlargements use identical crop regions and magnification.
    }
    \label{fig:qual_driving}
    \vspace{-1em}
\end{figure*}

\subsection{Automated Trajectory Construction}
We convert grounding annotations into executable trajectories with action-aligned reasoning in four steps.

\vspace{2pt}
\noindent\textbf{Step 1: Model-induced initialization.}
A frozen grounding model provides predictions that capture realistic inference errors.
For multi-instance expressions, we align predictions and targets through maximum-IoU one-to-one matching.
Matched predictions are retained or refined; unmatched predictions are deleted, and missing targets are added.

\vspace{2pt}
\noindent\textbf{Step 2: Geometry-driven action planning.}
We plan the action sequence before generating textual reasoning.
Predictions with IoU $\geq 0.95$ terminate with \texttt{<end>}, while those in $[0.5,0.95)$ are refined with \texttt{<move>}.
Predictions in $[0.3,0.5)$ remain for refinement only if a visual check confirms the correct target.
Those below $0.3$ or unsuitable for refinement are replaced through
\texttt{<delete>}$\rightarrow$\texttt{<add>}$\rightarrow$\texttt{<move>}.
For each boundary, the planner selects the largest movement toward the target that does not overshoot; residuals below three pixels map to \texttt{<mv0>}.
Actions are executed sequentially, updating the box before planning the next move.
Refinement stops when IoU reaches $0.95$, no effective movement remains, or four \texttt{<move>} actions have been applied.
Each \texttt{<add>} initializes a coarse box with IoU sampled from
$[0.30,0.50)$, $[0.50,0.70)$, or $[0.70,0.85)$
with probabilities $0.15$, $0.50$, and $0.35$, followed by the same refinement procedure.

\vspace{2pt}
\noindent\textbf{Step 3: Action-conditioned reasoning annotation.}
Given the image, expression, current box, and planned action, a multimodal teacher writes a concise \texttt{<think>} span describing visual evidence.
The geometric trajectory remains fixed.
Reasoning text must exclude ground-truth coordinates, IoU values, pixel offsets, movement-token values, and other supervision-only information.
Fig.~\ref{fig:dataset_prompt} provides the prompt.

\vspace{2pt}
\noindent\textbf{Step 4: Replay verification and balancing.}
We replay trajectories with the ThinkLoc executor and reject malformed or truncated sequences, invalid actions, unresolved ambiguities, low-quality rationales, and supervision leakage.
Both step-level and trajectory-level quality scores must be at least $4/5$.
To reduce the dominance of accurate predictions and \texttt{<end>}-only trajectories, we balance the cold-start data across difficulty levels and action types:
$10\%$ severe errors with initial IoU below $0.5$;
$30\%$, $20\%$, and $10\%$ corrections in $[0.5,0.75)$, $[0.75,0.9)$, and $[0.9,0.95)$, respectively;
$15\%$ terminal or near-terminal cases;
and $15\%$ multi-instance or \texttt{<add>}/\texttt{<delete>} trajectories.

\begin{figure*}[t]
    \centering
    \includegraphics[width=0.9\textwidth]{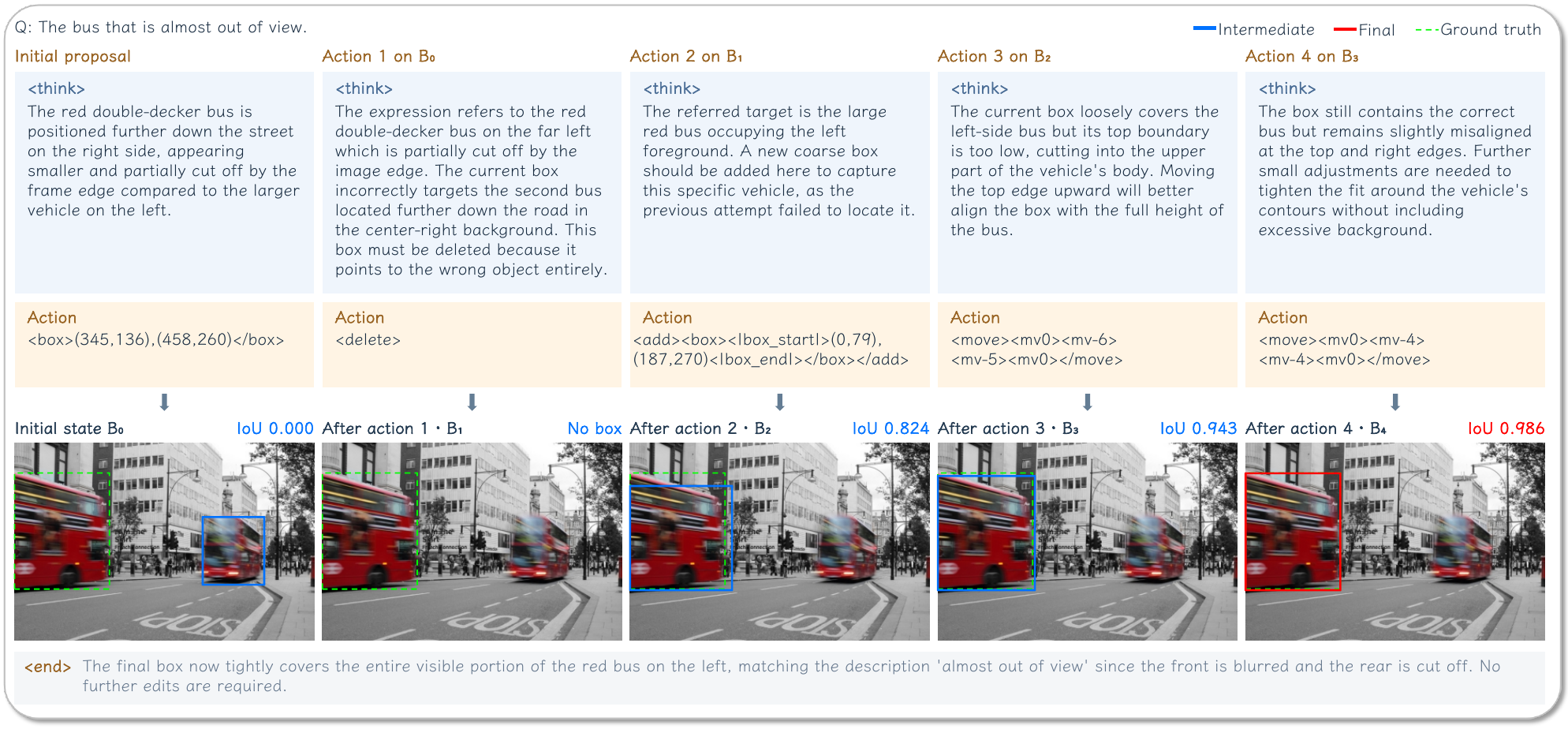}
    \caption{
    \textbf{Target reassessment and progressive boundary refinement.}
    ThinkLoc replaces an incorrect target hypothesis and refines the recovered localization through two successive updates. Each displayed state follows execution of the action directly above it.}
    \label{fig:qual_bus_trajectory}
    \vspace{-1em}
\end{figure*}

\section{E\texorpdfstring{$^2$}{2}RPO Algorithm}
\label{sec:e2rpo_algorithm}
Algorithm~\ref{alg:e2rpo} details E$^2$RPO, which assigns geometric credit to localization actions and incorporates counterfactual evidence into policy optimization.

\noindent\textbf{Route Execution and Utility.}
Executing actions from the initial proposal reconstructs $B_t$ in Eq.~(3) of the main paper.
Each \texttt{<move>} scales displacements by current box dimensions and clips coordinates to valid bounds.
Decoding reuses the visual context without reinserting updated coordinates.
Instance identifiers track routes with fixed ground-truth associations, ending with \texttt{<end>} or \texttt{<delete>}.
For \texttt{<move>}, directional utility $D$ is the fraction of boundaries moved closer to ground truth, counting unchanged boundaries only if already aligned.
Given initial and final IoUs $q_0$ and $q_T$, Tab.~\ref{tab:progress_discretization} specifies progress score $\Phi$ from $q_T$, gain $\Delta=q_T-q_0$, and recovery $\gamma=\Delta/\max(1-q_0,10^{-4})$.
Under the evaluation matching criterion (IoU $\geq 0.5$), \texttt{<add>} and \texttt{<delete>} receive utility $1$ for correctly localizing an unmatched ground-truth instance and removing an unmatched prediction, respectively, and $0$ otherwise.
All route utilities lie in $[0,1]$ before advantage normalization.

\begin{table}[t]
\centering
\caption{\textbf{Movement progress thresholds.} We assign the highest score whose requirements are satisfied. Either of the first two rows yields $\Phi = 1$. If no row applies, $\Phi = 0$. }
\label{tab:progress_discretization}
\small
\setlength{\tabcolsep}{18pt}
\renewcommand{\arraystretch}{1.08}
\resizebox{0.9\columnwidth}{!}{%
\begin{tabular}{@{}cccc@{}}
\toprule
\multirow{2}{*}{\textbf{Score} $\Phi$} & \multicolumn{3}{c}{\textbf{Minimum required value}} \\
\cmidrule(lr){2-4}
& \textbf{Final IoU} $q_T$ & \textbf{Gain} $\Delta$ & \textbf{Recovery} $\gamma$ \\
\midrule
\multirow{2}{*}{1.00} & 0.95 & 0.005 & --- \\
& 0.90 & 0.010 & 0.10 \\
\addlinespace[2pt]
0.50 & 0.50 & 0.005 & 0.05 \\
0.25 & 0.50 & 0.002 & 0.02 \\
\bottomrule
\end{tabular}%
}
\end{table}

\noindent\textbf{Credit Assignment.}
Response advantages are normalized across rollouts for each prompt, while route advantages are normalized across all active routes from those rollouts. $\mathcal J_{\mathrm{base}}$ uses route advantages on credited action tokens and response advantages elsewhere, averaging over valid response tokens. $\mathcal J_{\mathrm{edge}}$ applies the evidence bonus to eligible actions, averaging over tokens within each route, routes within each response, and responses with active routes. Zero-bonus routes remain in the normalization. Both objectives use the original images, with advantages and evidence scores detached.

\noindent\textbf{Counterfactual Evidence.}
Masks are defined on the merged visual-token grid using patch-center locations. We select a one-cell-wide inner boundary band for matched targets, or the target interior for routes containing a credited \texttt{<add>}. Under \texttt{sample\_union}, masks from active routes are merged into one counterfactual input per response. Selected patchified pixel inputs are replaced with the image-wise mean patch vector before visual encoding, preserving token positions and textual inputs. The behavior policy scores the unchanged response under the masked input without gradients or resampling. Evidence scores therefore reflect sensitivity to the combined visual perturbation.

\section{Additional Qualitative Results}
\label{sec:additional_qualitative}

\noindent\textbf{Qualitative Results in Autonomous Driving.}
Fig.~\ref{fig:qual_driving} compares ThinkLoc with Qwen3-VL on traffic-sign localization in challenging driving scenes.
ThinkLoc recovers small and distant signs missed by Qwen3-VL, including those in rainy and nighttime conditions.
The enlarged views also show tighter boundaries around adjacent signs.
These examples illustrate the benefit of localization evolution in complex driving scenarios, where a single prediction may struggle to capture all relevant objects and their precise spatial extent.

\vspace{3pt}
\noindent\textbf{Illustration of Grounding Actions.}
For clarity and brevity, Fig.~\ref{fig:format} of the main paper illustrates the workflow through a schematic sequence of box predictions and grounding actions.
Fig.~\ref{fig:qual_bus_trajectory} shows the actual model output for the same image and query, including the complete action sequence and intermediate localizations.
The action sequence adapts to the prediction, allocating refinement effort where correction is needed.
When the initial localization is sufficiently accurate, ThinkLoc emits \texttt{<end>} directly, avoiding unnecessary computation and potential overcorrection (Tab.~\ref{tab:adaptive_localization}).

\begin{figure*}[t]
    \centering
    \includegraphics[width=0.9\textwidth]{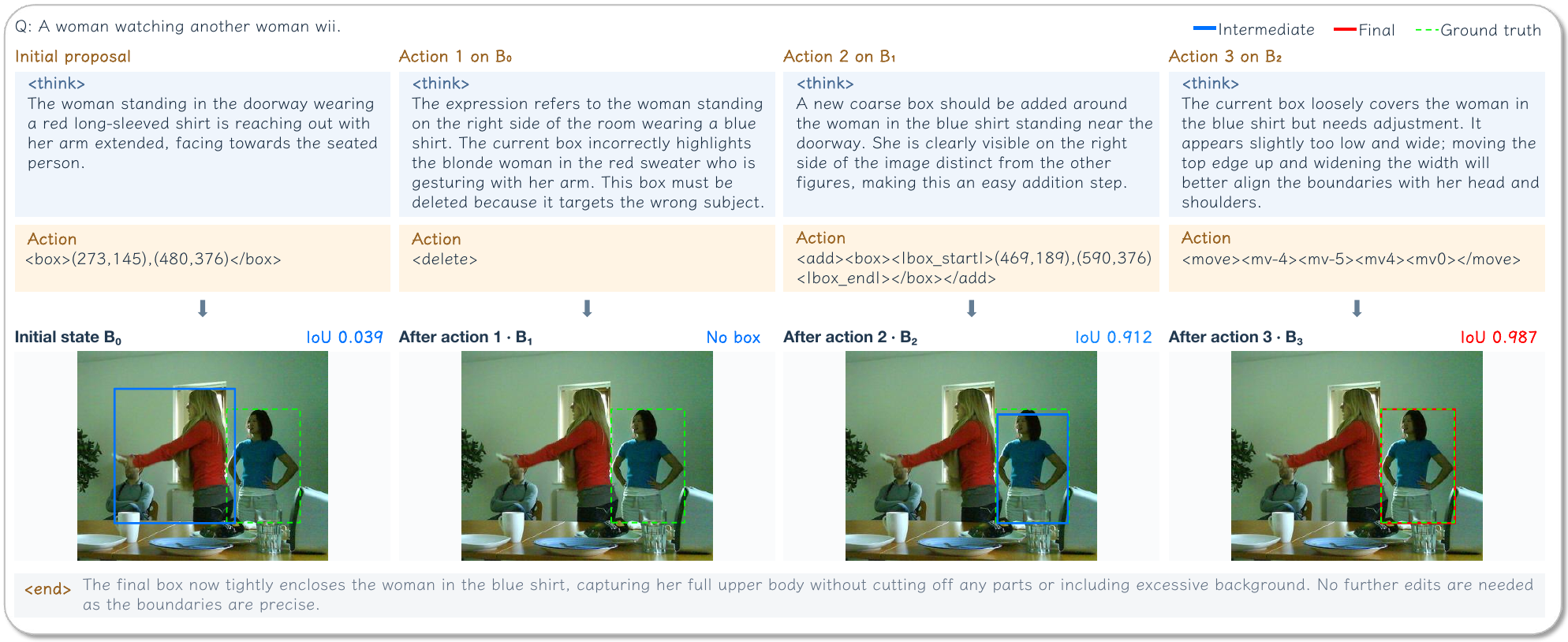}
    \caption{
    \textbf{Localization guided by semantic reassessment.}
    Semantic reasoning replaces an incorrect target hypothesis, after which localization actions recover precise boundaries.
    Each displayed localization follows execution of the action directly above it.
    }
    \label{fig:qual_success_replacement}
    \vspace{-1em}
\end{figure*}

\begin{figure*}[p]
    \centering

    \includegraphics[
        width=\textwidth,
        height=0.285\textheight,
        keepaspectratio
    ]{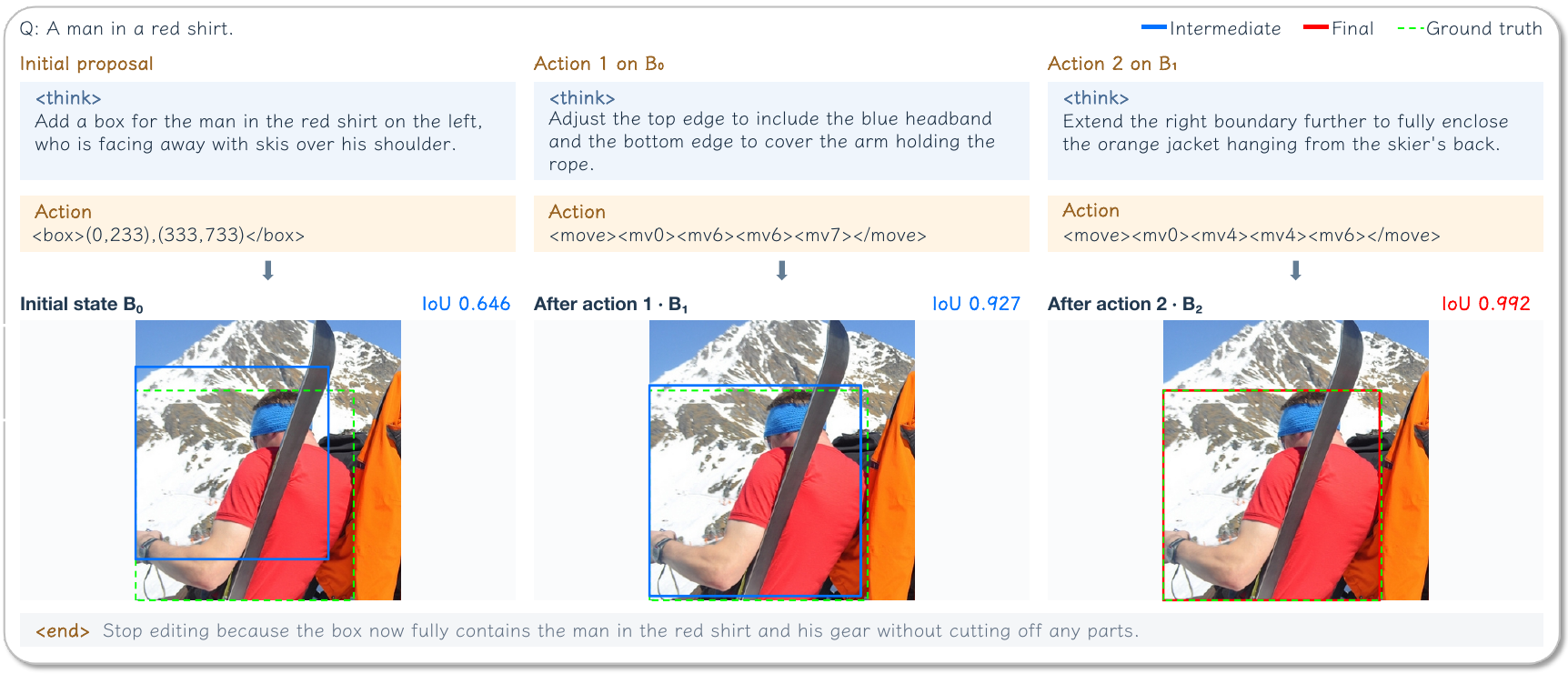}
    \caption{
    {\textbf{Precise localization after semantic resolution.}
    Once the target is correctly identified, successive localization actions correct its spatial extent, increasing IoU from $0.646$ to $0.992$.
    Each displayed localization follows execution of the action directly above it.
    }}
    \label{fig:qual_success_refinement}

    \vspace{0.5em}

    \includegraphics[
        width=\textwidth,
        height=0.285\textheight,
        keepaspectratio
    ]{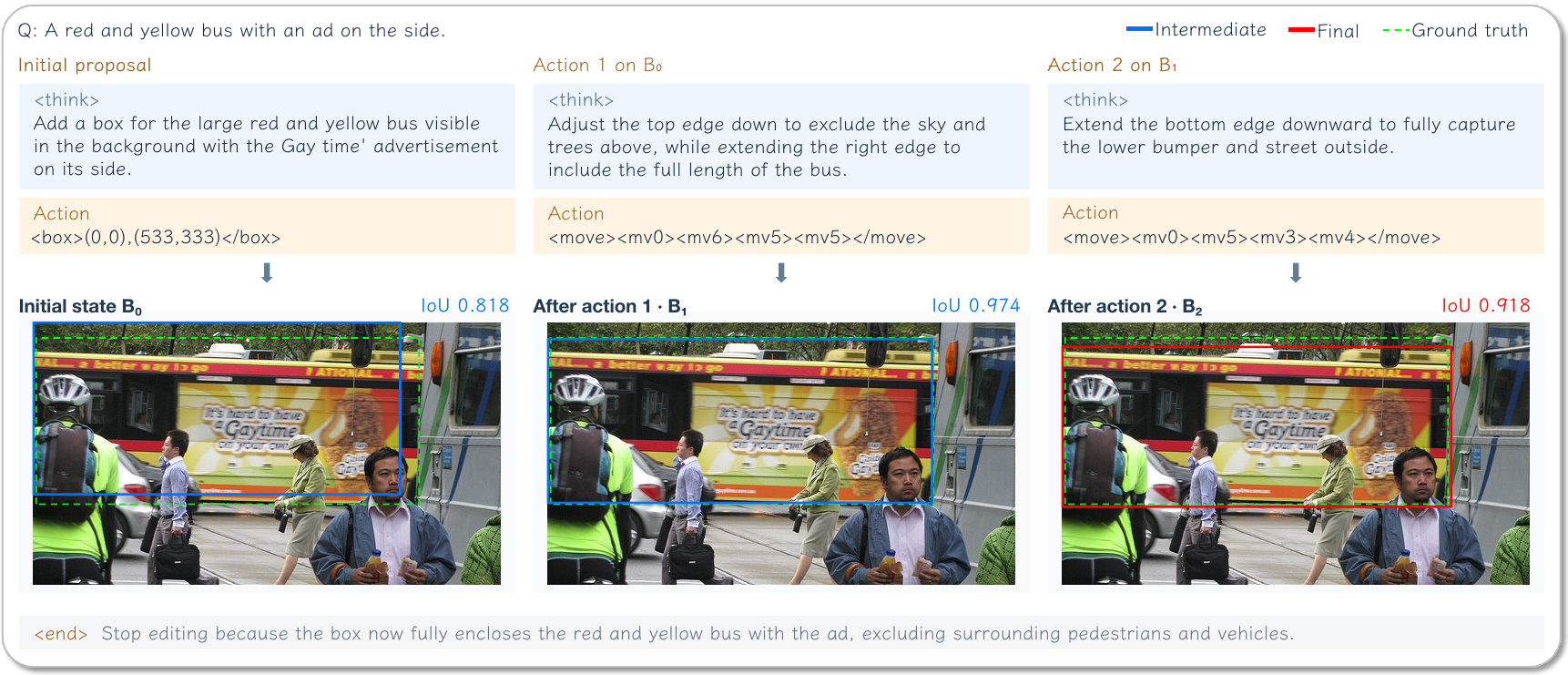}
    \caption{%
        \textbf{Overcorrection after an accurate localization.}
        An unnecessary second update reduces IoU from $0.974$ to $0.918$,
        illustrating the importance of timely termination.
        Each displayed state follows execution of the action directly above it.
    }
    \label{fig:qual_failure_overcorrection}

    \vspace{0.5em}

    \includegraphics[
        width=\textwidth,
        height=0.285\textheight,
        keepaspectratio
    ]{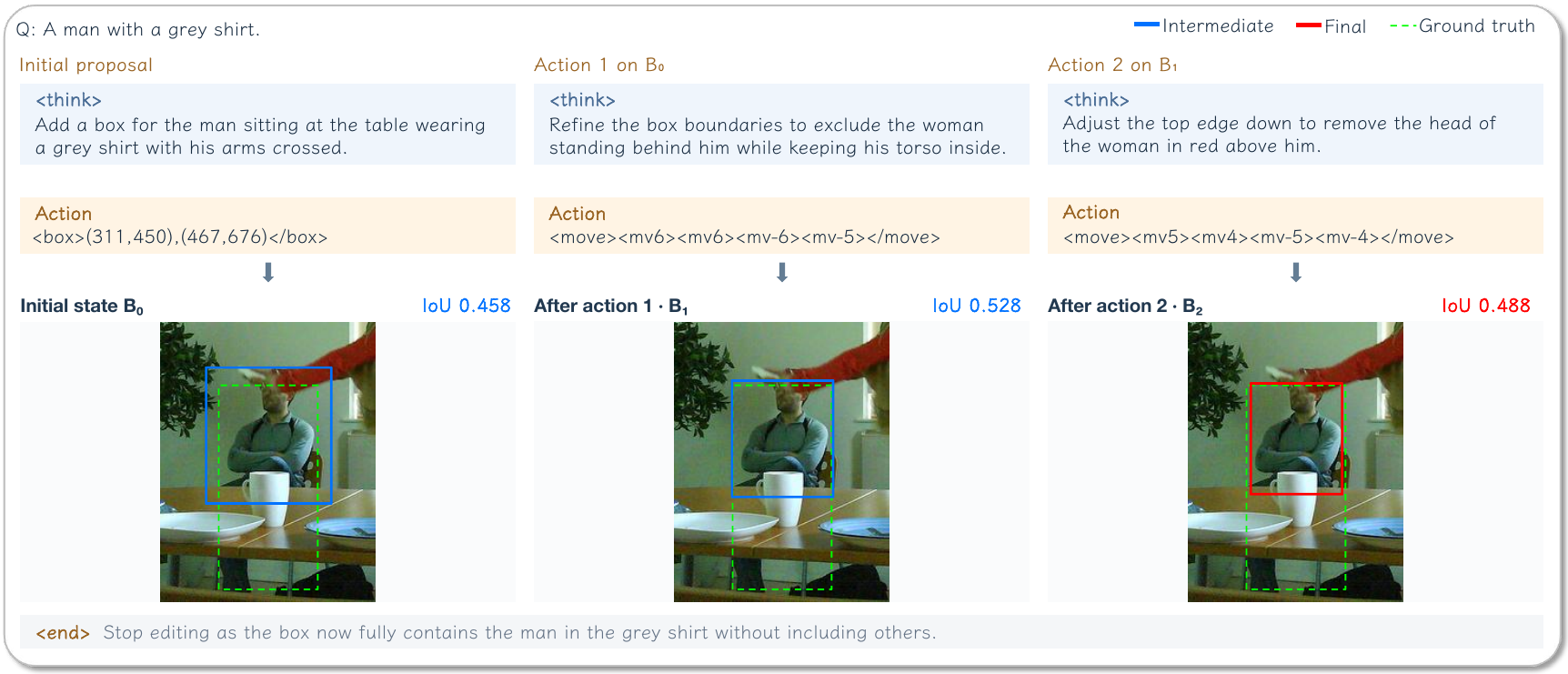}
    \caption{%
        \textbf{Correct target identification with incomplete coverage.}
        Successive contractions retain the target's upper body but fail
        to recover its full annotated extent, despite a confident stop decision.
        Each displayed state follows execution of the action directly above it.
    }
    \label{fig:qual_failure_coverage}

\end{figure*}

\begin{figure*}[thbp]
    \centering
    \includegraphics[width=\linewidth]{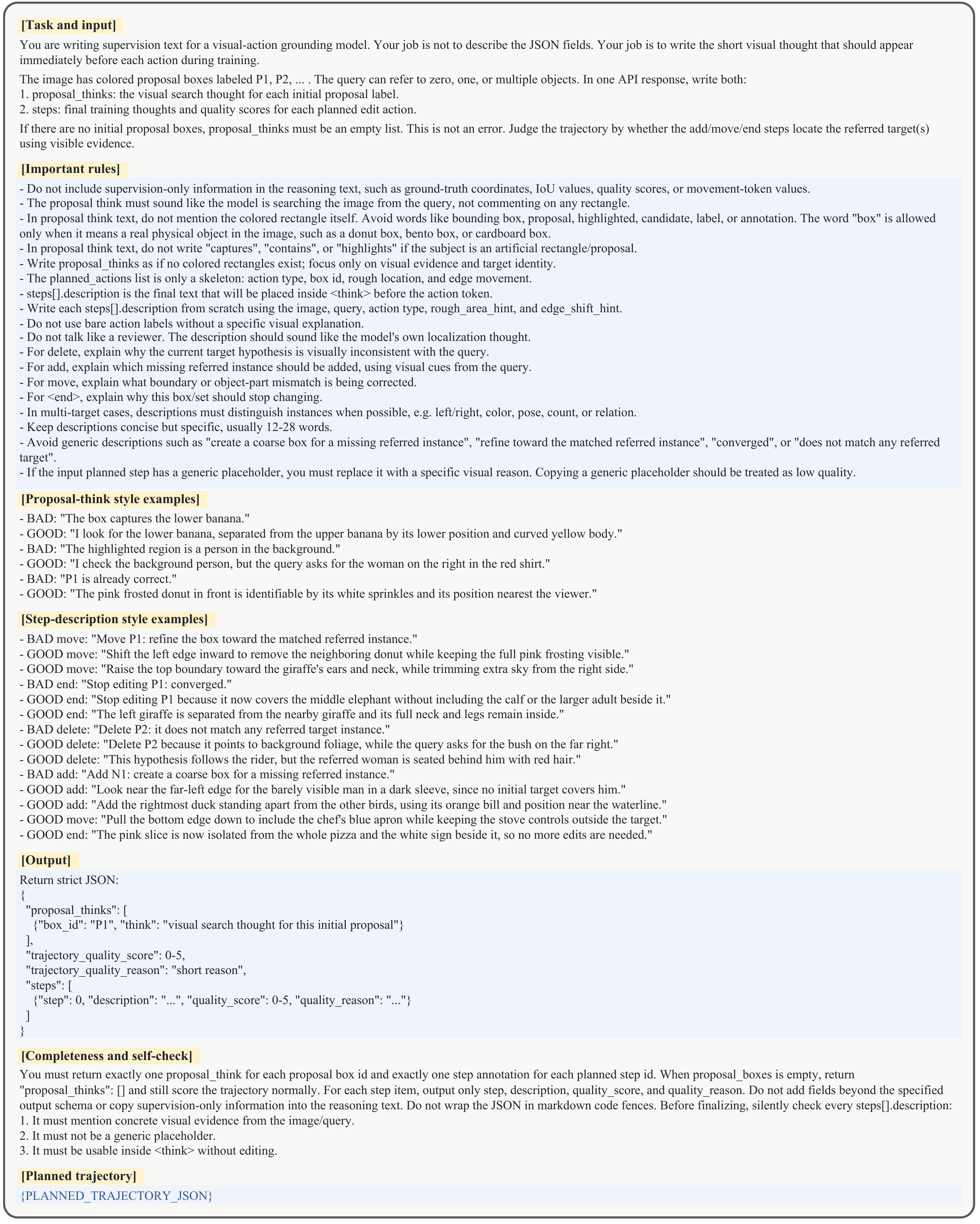}
    \caption{\textbf{Prompt template for data  trajectory synthesis.} The template guides the teacher model to generate diagnostic rationales coupled with executable updates for spatial alignment.}
    \label{fig:dataset_prompt}
\end{figure*}

\vspace{3pt}
\noindent\textbf{Challenging Cases.}
ThinkLoc addresses both relational ambiguity and incomplete
spatial coverage.
In Fig.~\ref{fig:qual_success_replacement}, the initial prediction
selects the gesturing woman rather than the observer specified
by the query.
Through \texttt{<delete>} and \texttt{<add>}, ThinkLoc redirects
localization to the woman in blue, ultimately reaching $0.987$ IoU.
In Fig.~\ref{fig:qual_success_refinement}, the initial box identifies
the skier but omits part of his carried equipment.
Two \texttt{<move>} actions expand its coverage, raising IoU
from $0.646$ to $0.992$.
Together, these examples show how grounding actions support
target reassessment and boundary refinement within a reasoning
trajectory.

\noindent\textbf{Failure Cases.}
ThinkLoc can overcorrect accurate predictions or retain incomplete
target coverage.
In Fig.~\ref{fig:qual_failure_overcorrection}, a \texttt{<move>}
improves localization from $0.818$ to $0.974$ IoU,
but another update reduces it to $0.918$, highlighting the
importance of timely \texttt{<end>} decisions.
In Fig.~\ref{fig:qual_failure_coverage}, ThinkLoc identifies
the correct person but confines its corrections to the upper
body, ending at $0.488$ IoU.
These cases illustrate remaining challenges in deciding when
to stop and recognizing the full spatial extent of a target.

\section{Comparison with Related Methods}
ThinkLoc reasons through executable grounding actions, jointly revising target interpretation and spatial hypotheses within a single autoregressive trajectory.

\noindent\textbf{Localization Representation.}
Iterative Shrinking~\cite{sun2021iterativeshrinking} progressively contracts an image region, while GETok~\cite{getok} refines fixed-grid anchors using local offsets with predefined step sizes tied to image dimensions.
ThinkLoc instead operates directly on the current localization hypothesis: its \texttt{<move>} tokens encode geometrically spaced displacements scaled by the current box dimensions, supporting coarse corrections and fine boundary alignment without requiring grid-based initialization.
Beyond boundary updates, \texttt{<delete>} and \texttt{<add>} enable target reassessment, while \texttt{<end>} terminates refinement.
These primitives allow reasoning to guide both target selection and boundary refinement.
Under GETok's reported Acc@0.8 protocol, ThinkLoc improves average accuracy from 76.1 to 77.3 across six splits (Tab.~\ref{tab:getok_strict}).

\vspace{2pt}
\noindent\textbf{Refinement Structure.}
Ground-R1~\cite{cao2025groundr1} introduces cropped visual evidence, while IVT~\cite{ivt} feeds rendered box predictions back into the model.
CoEvolve~\cite{sun2026coevolve} constructs a region trajectory, then edits its coordinates with a separately trained bidirectional refiner while keeping the reasoning text fixed.
ThinkLoc instead uses executable grounding actions as reasoning steps that update the localization hypothesis.
Each action remains in the autoregressive history, informing subsequent semantic judgments and localization decisions.
The current box is reconstructed from the initial proposal and action history, while all steps reuse a single image encoding.
The same action interface accepts proposals from other VLMs (Fig.~\ref{fig:relatedwork}).
Since IVT was originally studied in a small-scale training setting, we adapt its visual-feedback strategy to ThinkLoc's training setup for a controlled comparison.
ThinkLoc improves Acc@0.9 by 4.2 points with 63.1\% lower latency over this baseline, and by 3.1 points with 46.0\% lower latency over our multi-turn baseline (Tab.~\ref{tab:iterative_comparison}).

\begin{table}[t]
    \centering
    \caption{\textbf{Comparison with iterative localization.} Accuracy on the fixed RefCOCOg validation subset under matched training settings, with average inference latency per sample.}
    \label{tab:iterative_comparison}
    \setlength{\tabcolsep}{10pt}
    \renewcommand{\arraystretch}{1.10}
    \resizebox{\columnwidth}{!}{%
        \begin{tabular}{lccc}
            \toprule
            \textbf{Method}
                & \textbf{Acc@0.5}~$\uparrow$
                & \textbf{Acc@0.9}~$\uparrow$
                & \textbf{Latency (s)}~$\downarrow$ \\
            \midrule
            IVT-style  & 84.9 & 52.1 & 8.90 \\
            Multi-turn & 85.2 & 53.2 & 6.07 \\
            \rowcolor{MoonwaterBlue!14}
            \textbf{ThinkLoc (Ours)}
                & \textbf{86.4}
                & \textbf{56.3}
                & \textbf{3.28} \\
            \bottomrule
        \end{tabular}%
    }
    \vspace{-0.5em}
\end{table}

\vspace{2pt}
\noindent\textbf{Evidence-Aware Optimization.}
PAPO~\cite{wang2026perceptionpapo} introduces a KL objective to encourage visual dependence, while SRPO~\cite{jiang2026structured} reweights sequence-level advantages according to perception and reasoning roles. E$^2$RPO derives localization-action advantages from geometric route utilities, retaining response-level credit for reasoning tokens. A \emph{bounded evidence} bonus then reinforces routes with positive utility and positive relative advantage, based on action-likelihood changes under visual masking. Interior and boundary masks reflect the distinct evidence sensitivities of initial proposals and boundary-refinement actions (Tab.~\ref{tab:action_evidence_dependence}). This connects evidence credit to verifiable localization outcomes. Boundary-focused credit further improves Acc@0.9 over random and area-matched interior masking (Tab.~\ref{tab:boundary_mask_ablation}), supporting the value of localization-specific evidence for learning coordinate corrections.

\begin{table}[t]
    \centering
    \caption{%
        \textbf{Comparison at Acc@0.8 under GETok's reported evaluation protocol.}
         VisionReasoner and GETok-R1 results are taken from GETok~\cite{getok}.
    }
    \label{tab:getok_strict}

    \setlength{\tabcolsep}{6pt}
    \renewcommand{\arraystretch}{1.10}
    \resizebox{\columnwidth}{!}{%
        \begin{tabular}{lccccccc}
            \toprule
            & \multicolumn{2}{c}{\textbf{RefCOCO}}
            & \multicolumn{2}{c}{\textbf{RefCOCO+}}
            & \multicolumn{2}{c}{\textbf{RefCOCOg}}
            & \textbf{Avg.} \\
            \cmidrule(lr){2-3}
            \cmidrule(lr){4-5}
            \cmidrule(lr){6-7}
            \textbf{Method}
                & Val & TestA
                & Val & TestA
                & Val & Test
                & $\uparrow$ \\
            \midrule
            VisionReasoner
                & 74.2 & 78.4 & 68.9 & 75.3
                & 72.1 & 73.2 & 73.7 \\
            GETok-R1
                & 75.6 & 80.1 & 71.6 & 78.2
                & 74.8 & 76.1 & 76.1 \\
            \rowcolor{MoonwaterBlue!14}
            \textbf{ThinkLoc (Ours)}
                & \textbf{76.8} & \textbf{80.9}
                & \textbf{74.3} & \textbf{80.4}
                & \textbf{74.9} & \textbf{76.5}
                & \textbf{77.3} \\
            \bottomrule
        \end{tabular}%
    }
    \vspace{-1em}
\end{table}

\section{Limitations and Future Work}

\noindent\textbf{Evidence Attribution.}
In multi-target scenes, spatially related instances may provide overlapping evidence for localization.
Our shared-mask design does not distinguish the contributions of individual regions to each correction.
An open direction is to selectively evaluate route-specific perturbations when this distinction matters, while retaining shared evaluations for efficiency.

\vspace{3pt}
\noindent\textbf{Small-Object Localization.}
ThinkLoc targets general-purpose grounding, where repeated invocation makes a single autoregressive trajectory with shared image encoding an efficient design choice. For very small objects, however, the initial visual representation may lack the detail needed for precise boundary correction. Coordinate refinement alone cannot recover visual details lost during image encoding. Selective cropping or higher-resolution observations could complement our grounding actions in these cases, motivating adaptive visual inspection while retaining single-encoding inference for routine queries.

\begin{algorithm*}[t]
\footnotesize
\DontPrintSemicolon
\SetCommentSty{EBlueComment}
\caption{\textbf{E$^2$RPO}: Edge-Evidence Relative Policy Optimization}
\label{alg:e2rpo}

\KwIn{
Dataset $\mathcal D=\{(I,q,Y^\star)\}$;
policy $\pi_\theta$; frozen reference $\pi_{\mathrm{ref}}$;
batch size $B$; group size $N$;
clipping parameter $\epsilon_c$;
normalization constant $\epsilon>0$;
KL coefficient $\beta$;
evidence-weight schedule $\lambda_s$; bounded gate $g$.
}
\KwOut{Optimized policy $\pi_\theta$.}

Define $\operatorname{Norm}(v;\mathcal V)
=\frac{v-\operatorname{mean}(\mathcal V)}
{\operatorname{std}(\mathcal V)+\epsilon}$\;

\For{each training iteration $s$}{
    Freeze $\theta_{\mathrm{old}}\leftarrow\theta$;
    sample $\{(I_i,q_i,Y_i^\star)\}_{i=1}^{B}\sim\mathcal D$\;

    \For{$i=1,\ldots,B$}{
        \tcp{1. Sample trajectories and evaluate utilities}
        \For{$j=1,\ldots,N$}{
            Sample $y_{i,j}\sim
            \pi_{\theta_{\mathrm{old}}}(\cdot\mid I_i,q_i)$,
            execute its actions, and compute response reward $R_{i,j}$\;
            Match hypotheses to $Y_i^\star$ to obtain active routes
            $\mathcal R_{i,j}$, utilities $U_{i,j,r}$,
            and disjoint credited token sets $\mathcal T_{i,j,r}$\;
            Cache $\ell^{\mathrm{orig}}_{i,j,t}\leftarrow
            \log\pi_{\theta_{\mathrm{old}}}
            (y_{i,j,t}\mid I_i,q_i,y_{i,j,<t})$
            for all valid response tokens\;
        }

        \tcp{2. Normalize and assign credit}
        $\mathcal V_i^{\mathrm{resp}}\leftarrow[R_{i,j}]_{j=1}^{N}$;
        $\mathcal V_i^{\mathrm{route}}\leftarrow
        [U_{i,j,r}]_{j=1,\ldots,N;\,r\in\mathcal R_{i,j}}$\;

        \For{$j=1,\ldots,N$}{
            $A_{i,j}^{\mathrm{resp}}\leftarrow
            \operatorname{Norm}(R_{i,j};\mathcal V_i^{\mathrm{resp}})$\;
            $A_{i,j,r}^{\mathrm{route}}\leftarrow
            \operatorname{Norm}(U_{i,j,r};\mathcal V_i^{\mathrm{route}})$,
            $\widetilde A_{i,j,r}\leftarrow0$
            for all $r\in\mathcal R_{i,j}$\;
            Initialize $A^{\mathrm{base}}_{i,j,t}
            \leftarrow A^{\mathrm{resp}}_{i,j}$ for all valid tokens;
            replace with $A_{i,j,r}^{\mathrm{route}}$
            wherever $t\in\mathcal T_{i,j,r}$\;

            \tcp{3. Compute evidence bonuses with a shared counterfactual}
            $\mathcal R_{i,j}^{\mathrm{valid}}\leftarrow
            \{r\in\mathcal R_{i,j}:
            r\text{ has a valid matched GT box},\
            |\mathcal T_{i,j,r}|>0\}$\;
            For each valid route, select patches $\mathcal M_{i,j,r}$
            from its matched GT box: interior if the route contains
            a credited \texttt{<add>}, boundary band otherwise\;
            $\mathcal M_{i,j}\leftarrow
            \bigcup_{r\in\mathcal R_{i,j}^{\mathrm{valid}}}
            \mathcal M_{i,j,r}$\;

            \If{$\mathcal M_{i,j}\neq\varnothing$}{
                $\widetilde I_{i,j}\leftarrow
                \operatorname{MeanFill}(I_i,\mathcal M_{i,j})$\;
                Score the unchanged sequence without gradients:
                $\ell^{\mathrm{mask}}_{i,j,t}\leftarrow
                \log\pi_{\theta_{\mathrm{old}}}
                (y_{i,j,t}\mid\widetilde I_{i,j},q_i,y_{i,j,<t})$\;

                \ForEach{$r\in\mathcal R_{i,j}^{\mathrm{valid}}$}{
                    $E_{i,j,r}\leftarrow
                    \displaystyle\frac{1}{|\mathcal T_{i,j,r}|}
                    \sum_{t\in\mathcal T_{i,j,r}}
                    (\ell^{\mathrm{orig}}_{i,j,t}
                    -\ell^{\mathrm{mask}}_{i,j,t})$\;
                    $\widetilde A_{i,j,r}\leftarrow
                    [A_{i,j,r}^{\mathrm{route}}]_+
                    \mathbf1[U_{i,j,r}>0]\,
                    [g(E_{i,j,r})-1]_+$\;
                }
            }
        }
    }

    \tcp{4. Optimize on original inputs}
    Detach all advantages and evidence scores\;
    Compute separately clipped objectives
    $\mathcal J_{\mathrm{base}}$ using $A^{\mathrm{base}}_{i,j,t}$
    and $\mathcal J_{\mathrm{edge}}$ using
    $\widetilde A_{i,j,r}$ on $\mathcal T_{i,j,r}$,
    both with clipping parameter $\epsilon_c$\;
    Update $\theta$ to maximize
    $\mathcal J_{\mathrm{base}}
    +\lambda_s\mathcal J_{\mathrm{edge}}
    -\beta\mathcal L_{\mathrm{KL}}$\;
}
\end{algorithm*}

\clearpage


\end{document}